\documentclass[10pt,twocolumn,letterpaper]{article}
\usepackage[pagenumbers]{cvpr} 
\usepackage{array,longtable,multirow,tabularx}
\usepackage{listings,tcolorbox}
\usepackage{float}
\tcbuselibrary{listings,skins}
\definecolor{gapgreen}{HTML}{16A34A}
\definecolor{appendixFBorder}{HTML}{7EA7CE}
\definecolor{appendixFBackground}{HTML}{F1F7FC}
\definecolor{DialogueNavy}{HTML}{17365D}
\definecolor{DialogueAccent}{HTML}{A3382C}

\tcbset{
  paperbox/.style={
    enhanced,
    width=\linewidth,
    colback=appendixFBackground,
    colframe=appendixFBorder,
    boxrule=1pt,
    arc=2.5mm,
    boxsep=1mm,
    left=8pt,
    right=8pt,
    top=6pt,
    bottom=6pt
  }
}

\lstdefinestyle{appendixF}{
  basicstyle=\ttfamily\small,
  columns=fixed,
  basewidth=0.62em,
  keepspaces=true,
  breaklines=true,
  breakatwhitespace=false,
  showstringspaces=false,
  frame=none
}

\newtcblisting{appendixFbox}{
  paperbox,
  listing only,
  listing engine=listings,
  listing options={style=appendixF}
}

\newtcolorbox{dialogueshowcase}{
  paperbox
}

\definecolor{cvprblue}{rgb}{0.21,0.49,0.74}
\usepackage[pagebackref,breaklinks,colorlinks,allcolors=cvprblue]{hyperref}
\usepackage{tabularx}
\usepackage{multirow}
\usepackage{booktabs}
\def\confName{CVPR}
\def\confYear{2027}

\title{ELLSA-Bench: Towards Omnimodal Benchmarking of Closed-Loop Human-Scene-Robot Interaction}
\author{%
  Renrui Zhang$^{1,*}$ \enspace
  Siyin Wang$^{2,*}$ \enspace
  Lei Ding$^{3}$ \enspace
  Siyuan Hou$^{2}$ \enspace
  Jun Wang$^{4}$ \enspace
  Chao Zhang$^{2,\dagger}$\\[1pt]
  {\small
    $^{1}$Institute of Automation, Chinese Academy of Sciences \enspace
    $^{2}$Tsinghua University \enspace
    $^{3}$Wuhan University \enspace
    $^{4}$Hithink
  }\\[1pt]
  {\small
    \href{mailto:zhangrenrui2024@ia.ac.cn}{\texttt{zhangrenrui2024@ia.ac.cn}} \enspace
    \href{mailto:wangsiyi23@mails.tsinghua.edu.cn}{\texttt{wangsiyi23@mails.tsinghua.edu.cn}} \enspace
    \href{mailto:cz277@tsinghua.edu.cn}{\texttt{cz277@tsinghua.edu.cn}}
  }\\[1pt]%
}

\begin{document}
\maketitle

\begingroup
  \renewcommand{\thefootnote}{*}
  \footnotetext[0]{Equal contribution.}

  \renewcommand{\thefootnote}{\ensuremath{\dagger}}
  \footnotetext[0]{Corresponding author.}

  \renewcommand{\thefootnote}{}
  \footnotetext[0]{The evaluation code and all scenarios are available at
    \url{https://huggingface.co/datasets/ZhangRR227/ELLSA-Bench}.}
\endgroup

\begin{abstract}
Real-world human-robot interaction is inherently continuous, multimodal and situated: robots must perceive, communicate and act while coordinating with humans and the surrounding environment. Despite rapid progress in embodied models, few support real-time omnimodal interaction\footnote{Omnimodal denotes the integrated loop of listening, seeing, speaking, and acting; multimodal refers to combinations of perceptual cues such as speech and vision.}, while existing benchmarks lack closed-loop settings that jointly evaluate these capabilities. We introduce \textbf{ELLSA-Bench}, a closed-loop benchmark for naturalistic omnimodal human-scene-robot interaction in simulated environments. ELLSA-Bench explicitly models human behaviors through speech, body motion, gestures and lip movements, and evaluates robots across audio-visual perception, spoken communication and physical action. It comprises 40 atomic scenarios across four families and three interaction levels, covering audiovisual grounding, human-robot collaboration, concurrent communication and action and interruption-aware interaction. To capture the continuous nature of real-world interaction, we incorporate full-duplex tasks requiring robots to listen and observe while speaking and acting. For evaluation, an LLM planner is used to generate scene-grounded interaction plans and synthesize temporally coordinated dialogue, human behaviors and robot actions for scalable naturalistic interaction generation. Finally, we introduce two complementary baselines for full-duplex interaction: a streaming end-to-end audio-visual-action model and an asynchronous agent-based framework, Robo-Harness. Experimental results show that current models can perform visual perception, speech interaction and action execution, yet struggle to coordinate these modalities during interaction.

\end{abstract}

\section{Introduction}

Recent advances in embodied intelligence are bringing robots closer to becoming useful assistants in everyday life~\citep{black2025pi05}. Realizing this potential requires more than acting on the physical world: robots must also understand and coordinate with the people who share it~\citep{puig2024habitat3}. When setting a table together, a person may request a cup, point to the intended object, and continue speaking as the robot reaches for it. Natural interaction is fluid: people coordinate seeing, listening, speaking and acting, often perceiving new cues while responding to their partners. This calls for omnimodal assistance that jointly integrates these four channels, bringing interaction with people and interaction with the physical environment into a shared, ongoing activity.

Research on embodied interaction models has advanced language-guided action, audiovisual intent understanding and spoken communication~\citep{black2025pi05,yao2025roboego,wang2026roboomni}. More integrated systems can speak while acting and respond to new human input during execution~\citep{wang2026ellsa,liu2025vitae}. These advances raise a broader question: how effectively can robots combine these capabilities during everyday assistance? Answering it requires evaluating not only task completion, but also how robots understand and coordinate with their human partners.

Existing benchmarks capture complementary aspects of this setting. Real-world recordings capture human speech and behavior, while streaming audiovisual benchmarks assess responses to unfolding inputs~\citep{wang2023holoassist,lu2026omniinteract}, but neither reflects how robot actions change the scene. Simulation benchmarks provide action-dependent feedback and increasingly incorporate human--robot collaboration~\citep{yang2025embodiedbench,chang2025partnr,liu2026hribench} yet rarely evaluate spoken interaction, expressive human behavior and physical execution together. This motivates a shared executable setting where human speech and behavior guide robots while robot actions reshape the environment, under standardized protocols for fair and reproducible evaluation. 

\begin{figure*}[t]
\centering\includegraphics[width=.85\linewidth]{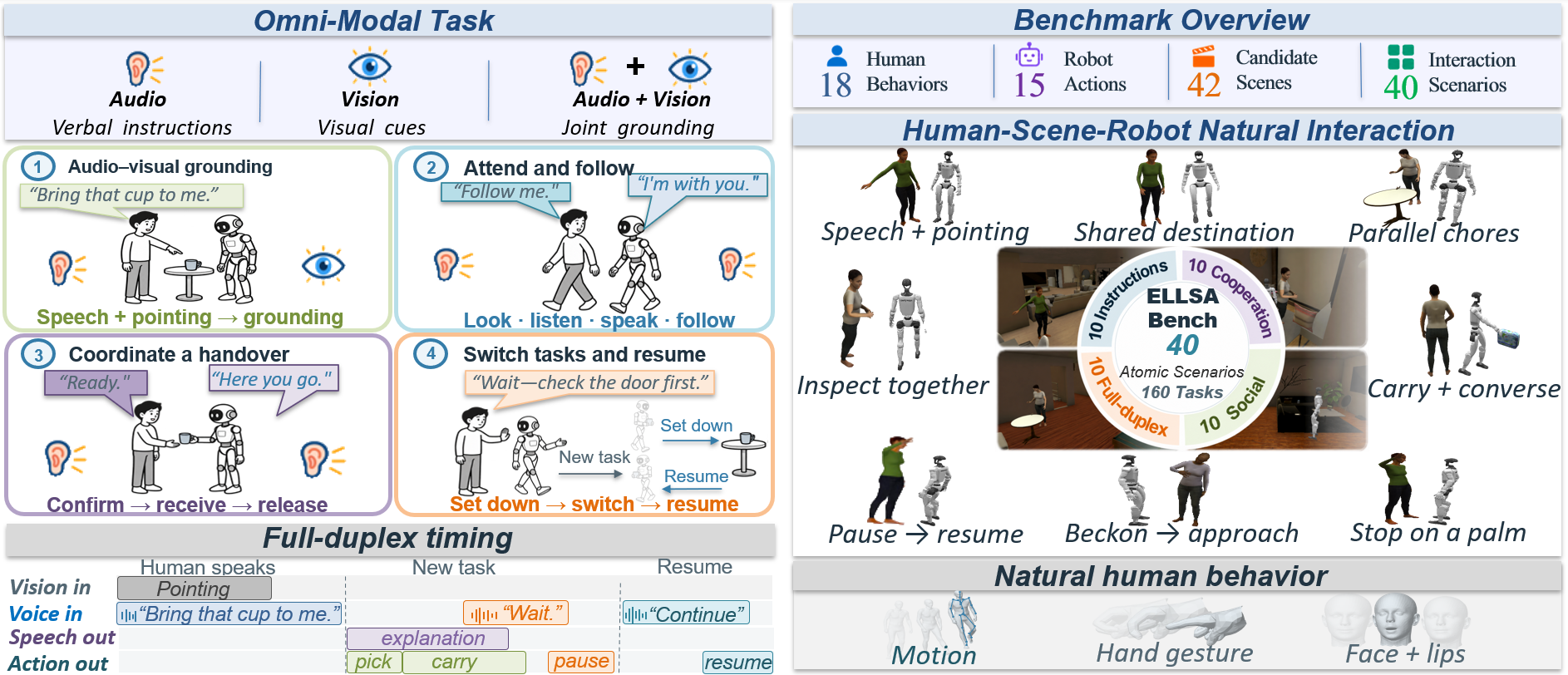}
\vspace{-6pt}
\caption{ELLSA-Bench overview. \textbf{Left:} Concurrent speech, vision and action enable human--scene--robot interaction, including full-duplex tasks.
\textbf{Right:} Diverse, realistic simulation scripts generate human behavior through synchronized speech, body motion, gestures and lip movements.}
\label{fig1}
\vspace{-10pt}
\end{figure*}

To address this need, we introduce \textbf{ELLSA-Bench}, a closed-loop simulation benchmark for naturalistic omnimodal human--scene--robot interaction (Figure~\ref{fig1}). Built on Habitat~3.0~\citep{puig2024habitat3}, it models humans with coordinated speech, body motion, gestures and lip movements. ELLSA-Bench contains 160 tasks across 40 atomic scenarios in four families, requiring robots to integrate speech, vision and action while interacting with humans and the environment. Selected full-duplex tasks further require robots to keep listening and observing while speaking or acting, with selective interruption and resumption. An automated LLM-based pipeline generates scene-grounded interaction plans and temporally coordinated human and robot behaviors, yielding 4,521 training examples.

We establish two complementary baselines: a finetuned streaming end-to-end audio-visual-action model and Robo-Harness, a zero-shot asynchronous agent framework.
Evaluation reveals persistent challenges in grounding visual human cues and coordinating modalities during ongoing interaction, particularly when robots must adapt one behavior to newly arriving cues while preserving unaffected actions and task state.
Our contributions are threefold:

\begin{itemize}
    \item We introduce \textbf{ELLSA-Bench}, the first closed-loop benchmark for naturalistic omnimodal human--scene--robot interaction, evaluating how robots coordinate with humans during scene perception and physical action.
    \item We develop construction and evaluation pipelines with naturalistic human modeling, diverse assistance scenarios and full-duplex interaction tasks. An LLM-based planner automatically generates scene-grounded interaction plans, enabling scalable synthesis of naturalistic embodied interactions.
    \item We establish two complementary baselines for full-duplex interaction, a fine-tuned streaming end-to-end model and a zero-shot asynchronous harness-based framework, and evaluate listening, looking, speaking and acting under a unified protocol.
\end{itemize}

\section{Related Work}

\subsection{Multimodal embodied interaction models}

Multimodal embodied interaction models connect human communication with robot perception and action. VLAS~\citep{zhao2025vlas} grounds spoken instructions in manipulation, while GIVE~\citep{liu2026give} and Gaze2Act~\citep{zuo2026gaze2act} incorporate gestures and gaze, respectively, to resolve human intent. RoboEgo~\citep{yao2025roboego}, RoboOmni~\citep{wang2026roboomni}, and EDITH~\citep{lee2026edith} combine multimodal human cues with embodied behavior, while MICoBot~\citep{yu2026micobot} uses dialogue to coordinate collaborative manipulation. ELLSA~\citep{wang2026ellsa} and VITA-E~\citep{liu2025vitae} explicitly target concurrent seeing, listening, speaking and acting.
However, systems that jointly support these capabilities during natural, continuous human--robot interaction remain limited. ELLSA-Bench provides a unified closed-loop benchmark for systematically evaluating how reliably models integrate multimodal understanding, communication and physical task execution in realistic human--robot assistance scenarios grounded in complex environments.%

\subsection{Data and benchmarks for situated interaction}

Real-world resources capture complementary aspects of human interaction: HoloAssist~\citep{wang2023holoassist} focuses on collaborative guidance, JRDB-Social~\citep{jahangard2024jrdbsocial} on social behavior, and SHREC~\citep{lee2026shrec} on social reasoning in human--robot conversations. EgoAVU~\citep{seth2026egoavu} evaluates egocentric audiovisual understanding, while VideoFDB~\citep{mazumdar2026videofdb} and OmniInteract~\citep{lu2026omniinteract} assess full-duplex and streaming interaction. In executable environments, VLABench~\citep{zhang2025vlabench} and EmbodiedBench~\citep{yang2025embodiedbench} benchmark household activities and manipulation. TEACh~\citep{padmakumar2022teach} adds text-based dialogue, while PARTNR~\citep{chang2025partnr} and HRIBench~\citep{liu2026hribench} emphasize human--robot coordination. However, recorded observations cannot reflect the effects of robot actions, and executable benchmarks offer limited joint coverage of speech, expressive human cues for speech interaction and action execution, and concurrent perception and response (Table~\ref{tab1}). This leaves natural, continuous assistance insufficiently evaluated. ELLSA-Bench addresses this gap by jointly evaluating these dimensions in a shared closed-loop setting.

\begin{table}[t]
    \centering
    \caption{Benchmark coverage comparison.
    $\checkmark$: support; $\triangle$: limited; ---: not targeted.}
    \label{tab1}
    \small
    \setlength{\tabcolsep}{1.5pt}
    \renewcommand{\arraystretch}{0.95}
    \setlength{\aboverulesep}{0.25ex}
    \setlength{\belowrulesep}{0.40ex}
    \vspace{-6pt}
    \begin{tabular*}{\linewidth}{@{\extracolsep{\fill}}lc*{5}{c}@{}}
        \toprule
        Resource & \begin{tabular}[c]{@{}c@{}}Closed\\loop\end{tabular}
        & Visual & Listen & Speak & Cue
        & \begin{tabular}[c]{@{}c@{}}Full\\Duplex\end{tabular} \\
        \midrule
        HoloAssist    & ---          & $\checkmark$ & $\triangle$  & ---          & $\checkmark$ & --- \\
        SHREC         & ---          & $\checkmark$ & $\triangle$  & ---          & $\triangle$  & --- \\
        VideoFDB      & ---          & $\checkmark$ & $\checkmark$ & $\checkmark$ & $\triangle$  & $\checkmark$ \\
        EmbodiedBench & $\checkmark$ & $\checkmark$ & ---          & ---          & ---          & --- \\
        TEACh         & $\checkmark$ & $\checkmark$ & ---          & ---          & ---          & --- \\
        HRIBench      & $\checkmark$ & $\checkmark$ & ---          & ---          & $\checkmark$ & --- \\
        \midrule
        \textbf{ELLSA-Bench} & $\checkmark$ & $\checkmark$ & $\checkmark$ & $\checkmark$ & $\checkmark$ & $\checkmark$ \\
        \bottomrule
    \end{tabular*}
\vspace{-10pt}
\end{table}

\section{ELLSA-Bench Benchmark}
\label{sec:3}

ELLSA-Bench models natural human-robot interaction as a temporally coordinated activity in a shared physical environment. Human speech and visible behaviors specify object referents, authorize actions, revise goals and regulate ongoing interaction. We align these communicative events with human and robot actions in an evolving scene via a pipeline integrating a scene-grounded interaction plan, spatially conditioned human behaviors, and state-dependent temporal execution.

\subsection{Benchmark Overview}\label{sec:3.1}

\textbf{Tasks and data} ELLSA-Bench covers verbal instruction understanding, nonverbal cue interpretation, human--robot--object relational reasoning, task and partner state tracking, intention adaptation, and social awareness for natural, fluid, real-time human--robot interaction. These tasks are organized into four families: \textbf{(1) Multimodal Instructions}: includes spoken object transfer, gesture-conditioned selection, successive pointing, reference clarification, nonverbal consent, relative movement, and ordered manipulation, evaluating multimodal grounding, ambiguity resolution, and goal-directed execution. \textbf{(2) Human--Robot Cooperation}: includes permission and readiness coordination, workspace clearing, parallel chores, coordinated placement, handovers, and object relays, testing partner-state tracking, possession coordination, and adaptive collaboration. \textbf{(3) Full-Duplex Control}: covers task reporting, goal revision, action pause/resumption, and selective interruption of speech or motion, requiring adaptation to changing intentions while maintaining interaction continuity. \textbf{(4) Social Interaction}: includes attention acquisition, conversational orientation and distance, walking while conversing, nonverbal feedback, turn management, and gesture games, assessing social awareness and coordination beyond task completion. The four families contain 40 atomic scenarios, ten per family. We provide 4,521 training examples and 160 manually revised and verified closed-loop test episodes: 120 single-scenario and 40 multi-scenario episodes connecting compatible tasks while preserving object states and dialogue context. Scenario specifications and data details are provided in Appendices~\ref{app:scenarios} and~\ref{app:data}, respectively.

\begin{figure}[tbp]

\centering
\includegraphics[width=.75\linewidth]{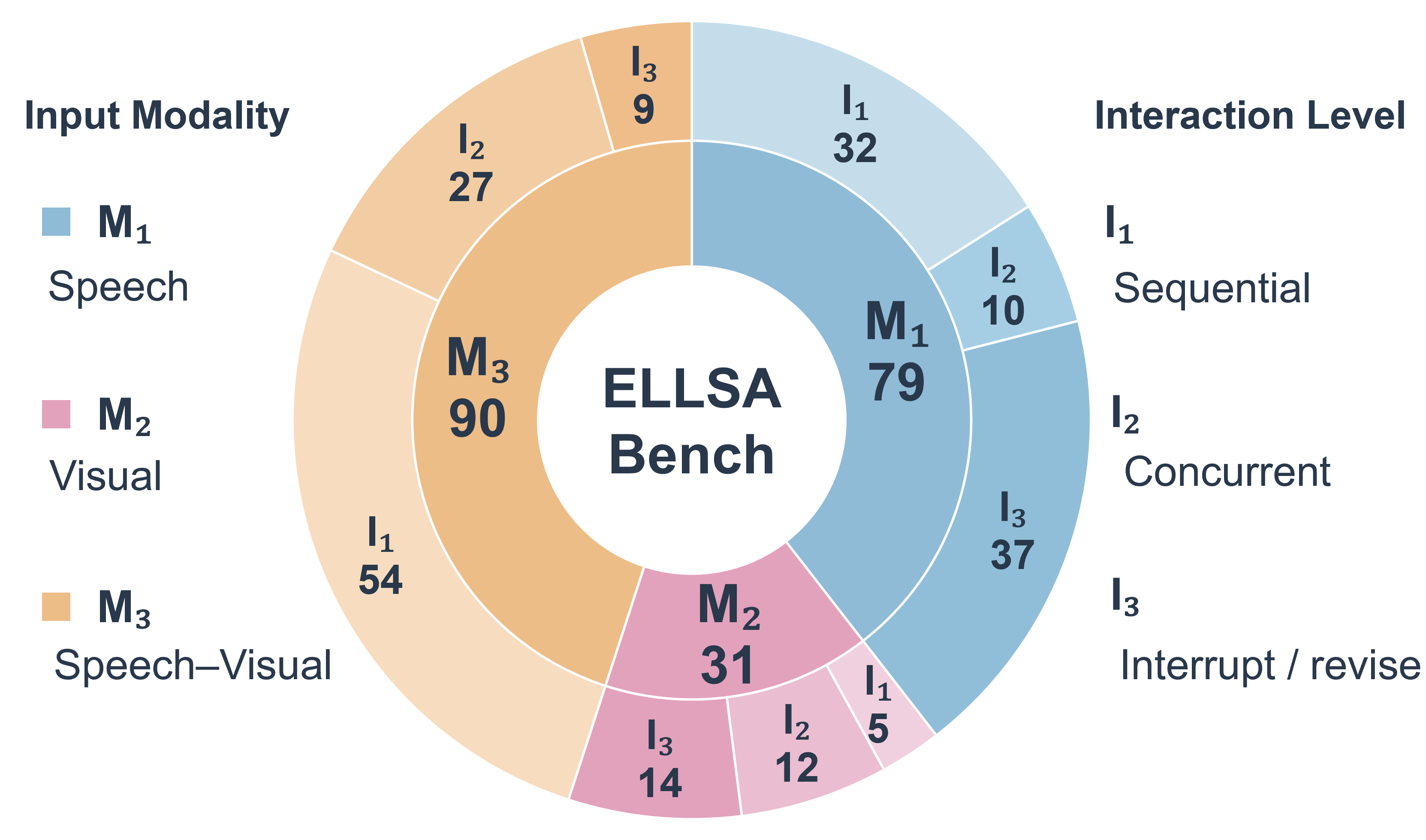}
\vspace{-6pt}
\caption{Interaction coverage.}
\label{fig2}
\vspace{-10pt}
\end{figure}

\begin{figure*}[t]
\centering\includegraphics[width=.92\linewidth]{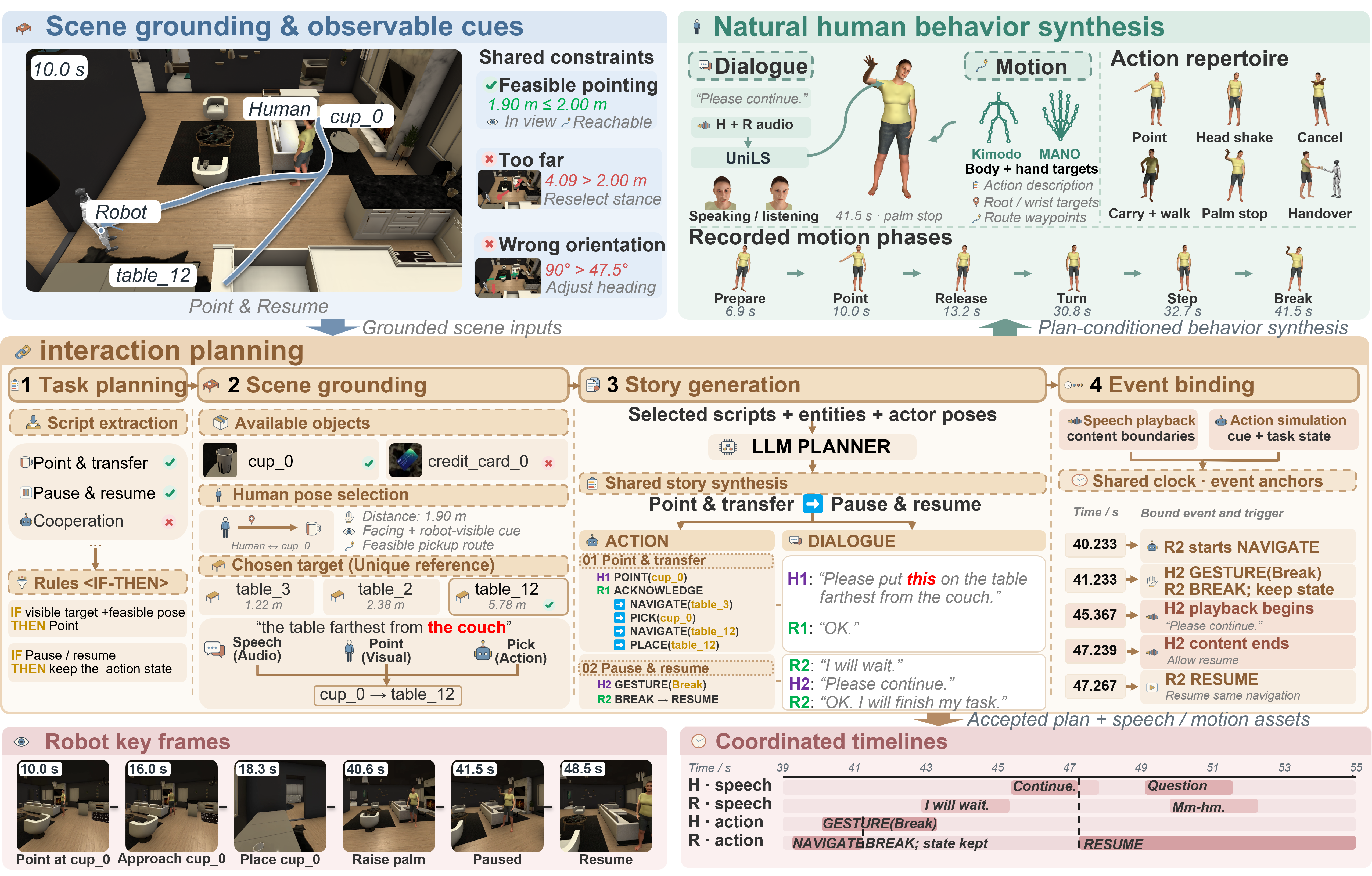}
\vspace{-6pt}
\caption{The interaction data generation pipeline. It shows how the full pointing and pause/resume tasks combine interaction planning, behavior generation and simulation event binding.}
\label{fig3}
\vspace{-10pt}
\end{figure*}

\textbf{Human dialogue and behavior} The ELLSA-Bench contains 987 utterances (6.17 per episode) across four complementary dialogue categories (detailed in Appendix~\ref{app:dialogue_data}). \textbf{General QA}, including items adapted from VoiceBench's CommonEval subset~\citep{chen2024voicebench}, assesses general conversational ability. During ongoing tasks, \textbf{State QA} covers questions about the surroundings, the robot's own actions, and task progress. \textbf{Full-Duplex QA} includes interruptions, backchannels and action-coupled exchanges that unfold alongside ongoing execution. \textbf{Task Reply} covers verbal responses to human action instructions, which require grounding spoken goals in the scene, sometimes jointly with visual cues. Human behavior spans 18 action types (Appendix~\ref{app:human-actions}). Alongside walking, object manipulation, and handovers, gestures such as pointing, nodding, waving, and stop signals support reference resolution, feedback, attention, and action control. To identify model strengths and weaknesses, we annotate task-relevant input as \textbf{\boldmath$M_1$ Speech} (requests), \textbf{\boldmath$M_2$ Visual} (human gestures), or \textbf{\boldmath$M_3$ Speech--Visual} (speech with visual cues),
and interaction level as \textbf{\boldmath$I_1$ Sequential} (ordered exchanges), \textbf{\boldmath$I_2$ Concurrent} (talking while acting), or \textbf{\boldmath$I_3$ Interrupt/Revise} (stopping or updating ongoing behavior), as shown in Figure~\ref{fig2}.

\textbf{Environments and robot actions} We use Habitat~3.0~\citep{puig2024habitat3} with the PARTNR environment setup~\citep{chang2025partnr}, HSSD scene assets~\citep{khanna2024hssd}, humanoid avatars, and a simulated Unitree G1~\citep{unitree_mujoco}. Training and test generation use separate scene pools, with ten held-out test layouts. The robot supports 15 actions (Appendix~\ref{app:robot-actions}), including grounded skills such as \texttt{NAVIGATE}, \texttt{PICK}, \texttt{PLACE}, \texttt{GIVE}, and \texttt{RECEIVE}, action confirmation via \texttt{ACKNOWLEDGE}, and left/right hand raises for gesture games. Low-dimensional \texttt{MOVE\_RELATIVE} and \texttt{TURN\_RELATIVE} commands specify travel distances and rotation angles from current observations, enabling flexible social positioning when facing, approaching, or following people. \texttt{BREAK}/\texttt{STOP}, \texttt{RESUME}, and \texttt{CANCEL} independently pause, resume, or cancel actions, testing full-duplex control and task continuity under interruption.

\subsection{Natural Human Behavior Synthesis}\label{sec:3.2}

To support more realistic human-robot interaction, we synthesize human body movements, hand gestures, and facial responses in Habitat, coordinating them with dialogue and robot actions throughout each scenario. We generate body motion using Kimodo~\citep{rempe2026kimodo}, conditioned on action descriptions, scene-derived root and wrist targets, and sparse navigation waypoints. These movements are complemented with MANO-based hand poses~\citep{romero2017mano}, aligning pointing, grasping, and release with the corresponding action phases. To coordinate visible behavior with the conversation, we use UniLS~\citep{chu2026unils} to generate speaking and listening facial motion from both participants’ delivered audio, including overlaps and interruptions.

\begin{figure*}[t]
\centering\includegraphics[width=.92\linewidth]{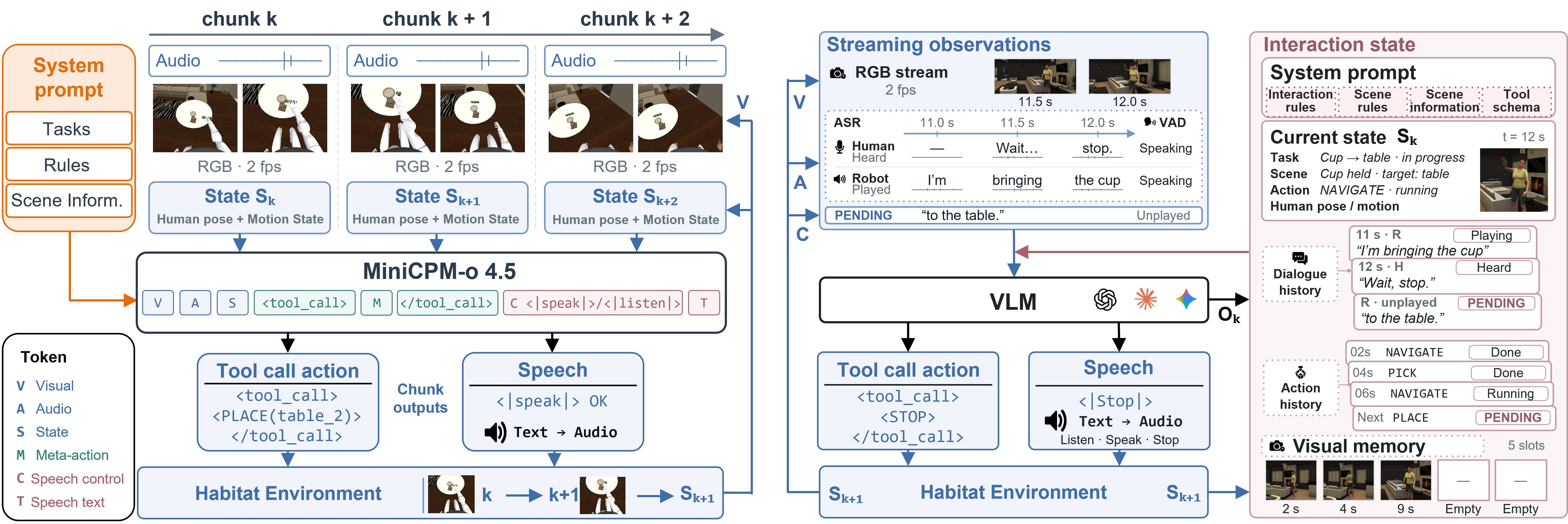}
\vspace{-6pt}
\caption{Two full-duplex interaction baselines. \textbf{Left:} An end-to-end embodied model based on MiniCPM-o 4.5. \textbf{Right:} A zero-shot Robo-Harness framework for asynchronous speech and action. }
\label{fig4}
\vspace{-10pt}
\end{figure*}

\subsection{Story-Driven Interaction Data Generation}\label{sec:3.3}

\textbf{Dynamic story generation} Constructing closed-loop human--robot episodes requires dialogue, human behaviors, robot actions, and scene states to remain coherent throughout an interaction. Manually specifying storylines, motions, trajectories, and event triggers for each episode is labor-intensive. To generate natural, scene-grounded human--robot interactions, we use an LLM task planner (DeepSeek-V4-Flash~\citep{deepseekai2026deepseekv4}) to coordinate generation from atomic task scripts, interaction rules, the current scene inventory, and available semantic meta-actions. The planner expands these inputs into a shared interaction plan, composing the storyline, human utterances and behaviors, robot reference actions, and their temporal dependencies. Concrete failures identified during validation provide feedback for bounded plan revisions. We represent the resulting plan as
\begin{equation}
\begin{aligned}
\mathcal P &= \operatorname{Expand}_{\mathrm{LLM}}(\mathcal T,\mathcal R,S_0)
\\
&= (\mathcal E_{\mathrm{dlg}},\mathcal E_{\mathrm{act}},
   \mathcal B,\mathcal D),
\end{aligned}
\end{equation}
where dialogue and action events share scene-entity bindings $\mathcal B$ and temporal dependencies $\mathcal D$. Task requirements remain consistent across episodes, while dialogue, interaction details, and the ordering of compatible tasks can vary. More details are shown in Appendix~\ref{app:story-generation}. %

\textbf{Joint grounding and observable interaction} The planner jointly grounds human communication, scene state, and robot behavior to generate natural, scene-consistent human--robot interactions. Spoken references, gestures, and robot operations are grounded to shared scene entities through a unified interaction state. Linguistic references are resolved through attribute- and relation-based descriptions, enabling unique object grounding among distractors (e.g., ''the cup on the table next to the sofa'' or ''the table farthest from the couch''). Multimodal cues such as pointing and gaze further constrain referent selection and resolve ambiguous expressions such as ''this.'' The planner maintains task-level constraints over human--robot--object relations, including object availability, possession states, spatial arrangements, and action dependencies. It also validates interaction feasibility by checking actor orientations, viewing geometry, navigation routes, and gesture visibility, ensuring that planned cooperation can be reliably executed in the scene.

\textbf{Coordinated timelines and state-dependent execution} Habitat executes the accepted plan through dialogue and action channels, each with human and robot tracks. These four tracks share a simulation clock and cross-channel dependencies, allowing speech, visible cues, and physical actions to overlap. The LLM planner specifies relative event order; execution binds it to action progress, geometric signals, measured speech-content boundaries, and live scene state. Thus, a human can provide feedback or request a change while the robot is speaking or moving, and the affected behavior can respond before it finishes. An interruption is triggered while its target remains active, while a paused action retains its state for permission-based resumption.

\section{Full-Duplex Interaction Baselines}\label{sec:4}

To evaluate continuous human--scene--robot interaction in ELLSA-Bench, we develop two complementary baselines for full-duplex interaction, where robots can see, listen, speak and act concurrently. Both approaches integrate streaming perception with communication and physical action, enabling robots to respond to emerging human cues while speaking or executing tasks. All streaming modalities are transmitted in 1-second chunks, and robot control is realized through tool calling over the meta-action interface introduced in Section~\ref{sec:3.1}. Structured simulator state is used only to expose observable execution information, such as agent positions, object custody, and action status. Future human dialogue, reference plans, and subsequent task events are never exposed to the models. Gesture labels and intended referents are not provided through structured state and must be inferred from visual observations.

\begin{figure*}[t]
\centering\includegraphics[width=.82\linewidth]{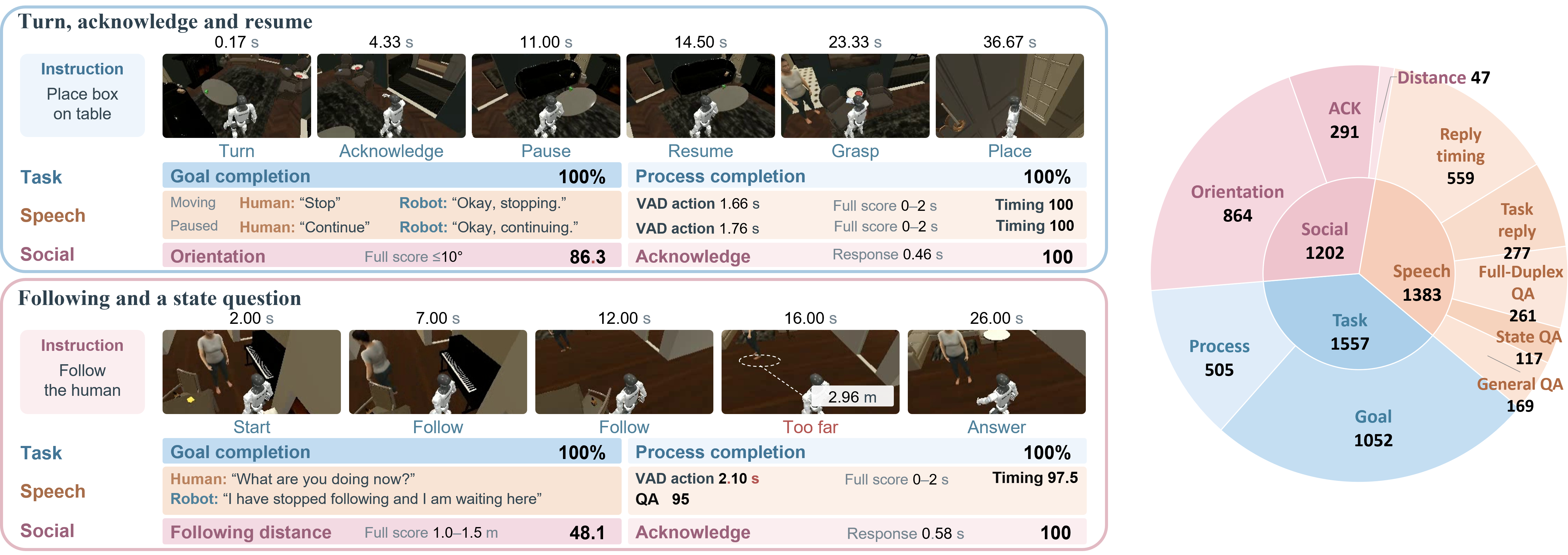}
\vspace{-6pt}
\caption{\textbf{Left:} Evaluation examples: pause-resume and human following with state QA. \textbf{Right:} Distribution of scoring checkpoints. }
\label{fig5}
\vspace{-10pt}
\end{figure*}

\textbf{End-to-end full-duplex audio-visual-action embodied model} We fine-tune MiniCPM-o 4.5~\citep{cui2026minicpmo45} on the interaction data generated in Section~\ref{sec:3.3}, extending its streaming audiovisual interface with robot actions. The inputs and outputs at decision step $k$ are
\begin{equation}
O_k=(A_k,V_k,S_k),
\qquad
Y_k=(M_k,T_k,C_k),
\label{eq:duplex_io}
\end{equation}
where $A_k$ contains the preceding second of human audio, $V_k$ contains available RGB frames sampled at 2 fps, and $S_k$ provides observed state updates. An initial prompt specifies the scene inventory and action rules. Subsequent inputs update human and robot positions, held objects, robot motion, and relative distance and bearing, while preceding observations and outputs remain in context. The model produces tool-call meta-actions $M_k$, speech text $T_k$, and interaction controls $C_k$ for listening and speaking. Action and speech outputs are routed separately, allowing motor and speech control to operate independently. We use LoRA~\citep{hu2022lora} and targeted control-output adaptation with supervision over actions, speech text, and control tokens (detailed in Appendix~\ref{app:full_duplex_finetuning}).

\textbf{Robo-Harness} Robo-Harness (detailed in Appendix~\ref{app:robo-harness}) connects a pretrained VLM to Habitat for zero-shot full-duplex interaction without task-specific weight updates. Its evolving interaction state integrates streaming audio and RGB chunks, human pose and motion, scene and execution states, dialogue and action histories, and five persistent visual-memory slots storing LLM-selected observations with timestamps and brief context notes. Human and robot speech are tracked separately through time-aligned ASR prefixes, playback progress and audio-based VAD, distinguishing received, delivered and unplayed speech. The system prompt provides rules and context for interpreting human behavior, grounding gestures and invoking valid meta-actions. The model outputs tool-call meta-actions, speech decisions and optional memory updates. Actions and synthesized speech execute through independent asynchronous channels supporting interruption, pausing, resumption and cancellation. Execution receipts and observations update the state as simulation advances asynchronously, enabling concurrent perception, listening, speaking and action to emulate full-duplex interaction, with real-time responsiveness assumed rather than guaranteed.

\section{Closed-Loop Evaluation}\label{sec:5}

Natural human--robot interaction is continuous and multimodal: speech and visible cues guide physical actions, while those actions reshape the scene and subsequent exchanges. ELLSA-Bench tests these coupled behaviors within shared closed-loop episodes. We evaluate \textbf{task performance} ($T$) for goal achievement and process compliance, \textbf{social coordination} ($S$) for physical coordination with the human partner, and \textbf{spoken interaction} ($V$) for response content, timing, and conversational control. These dimensions are complementary: completing a task does not establish that the robot attended to its partner or handled an interruption appropriately. Each dimension and constituent metric can be reported separately, while behaviors involving multiple modalities are judged from their joint evidence. Figure~\ref{fig5} presents transport and following showcases and the distribution of 4,142 configured checkpoints across 160 test episodes. Appendix~\ref{app:oi_metrics} provides a detailed scoring protocol.

\textbf{Closed-loop execution and assessment}
Human cues follow modality-specific triggers tied to the robot's actual behavior and evolving scene. For \textbf{speech}, ordinary turns respect required quiet intervals, while interruptions and backchannels occur during an active target utterance. Silero VAD~\citep{silero_vad} estimates acoustic boundaries, and Whisper~\citep{pmlr-v202-radford23a} locally transcribes played speech for content assessment. For \textbf{visual and spatial cues}, triggers may depend on relative distance, viewing direction, and line of sight; robot-view frames and recorded poses verify cue visibility and support assessment of pointing-based selection, facing, and following. For \textbf{actions and task states}, observed progress and physical relations trigger cues during carrying, handover, or placement, while state rules verify outcomes such as possession transfer, pausing, and authorized resumption. A shared timeline enables joint evaluation of cues and responses across modalities. A multimodal semantic judge evaluates replies and state questions against transcripts, dialogue history, scene state, and aligned visual keyframes.

\begin{table*}[t]
\centering
\small
\setlength{\tabcolsep}{3pt}
\caption{Task success rates (SR, \%) and task scores ($T$).
Gap denotes Composed minus Single.}
\label{tab:omni_overall}
\vspace{-6pt}
\begin{tabular}{lcccccc|cccc}
\toprule
\multirow{2}{*}{Model}
& \multicolumn{6}{c|}{Success rate (\%)}
& \multicolumn{4}{c}{$T$} \\
& Single & Composed & Stage 1 & Stage 2 & Gap & Overall
& MI & HC & FD & SI \\
\midrule
\multicolumn{7}{l|}{\textcolor{gray}{End-to-end}}
& \multicolumn{4}{c}{} \\

FT-MiniCPM-o
& 36.67 & 17.50 & 45.00 & 35.00
& \textcolor{gapgreen}{-19.17} & 31.88
& 42.87 & 72.23 & 67.74 & 29.84 \\

\midrule
\multicolumn{7}{l|}{\textcolor{gray}{Robo Harness}}
& \multicolumn{4}{c}{} \\

GPT-5.6 Luna
& 55.83 & 25.00 & 57.50 & 37.50
& \textcolor{gapgreen}{-30.83} & 48.13
& 53.77 & 80.45 & 88.38 & 56.31 \\

GPT-5.6 Terra
& 63.33 & 30.00 & 55.00 & 45.00
& \textcolor{gapgreen}{-33.33} & 55.00
& 58.92 & 88.43 & 90.81 & 53.83 \\

Gemini 3.8 Flash
& \textbf{65.83} & \textbf{40.00} & 62.50 & \textbf{57.50}
& \textcolor{gapgreen}{-25.83} & \textbf{59.38}
& \textbf{74.06} & \textbf{95.42} & \textbf{93.32} & 58.67 \\

Claude Sonnet 5
& 59.17 & 25.00 & 62.50 & 42.50
& \textcolor{gapgreen}{\textbf{-34.17}} & 50.63
& 55.39 & 90.97 & 90.30 & 53.48 \\

DeepSeek-V4.1-Flash
& 57.50 & 32.50 & \textbf{70.00} & 47.50
& \textcolor{gapgreen}{-25.00} & 51.25
& 63.06 & 89.62 & 87.39 & \textbf{59.95} \\

\bottomrule
\end{tabular}
\vspace{-8pt}
\end{table*}

\begin{table*}[t]
\centering
\caption{Scores by task-bearing modality (left) and interaction level (right).}
\label{tab:omni_capabilities}
\small
\setlength{\tabcolsep}{1.2pt}
\renewcommand{\arraystretch}{1.15}
\vspace{-8pt}
\begin{tabular*}{\linewidth}{@{\extracolsep{\fill}}l*{9}{c}|*{9}{c}@{}}
\toprule
\multirow{3}{*}{Model}
& \multicolumn{9}{c|}{Task-bearing modality}
& \multicolumn{9}{c}{Interaction level} \\

& \multicolumn{3}{c}{$M_1$}
& \multicolumn{3}{c}{$M_2$}
& \multicolumn{3}{c|}{$M_3$}
& \multicolumn{3}{c}{$I_1$}
& \multicolumn{3}{c}{$I_2$}
& \multicolumn{3}{c}{$I_3$} \\

\cmidrule(lr){2-4}
\cmidrule(lr){5-7}
\cmidrule(lr){8-10}
\cmidrule(lr){11-13}
\cmidrule(lr){14-16}
\cmidrule(lr){17-19}

& $T$ & $S$ & $V$
& $T$ & $S$ & $V$
& $T$ & $S$ & $V$
& $T$ & $S$ & $V$
& $T$ & $S$ & $V$
& $T$ & $S$ & $V$ \\
\midrule

\multicolumn{10}{l|}{\textcolor{gray}{End-to-end}}
& \multicolumn{9}{c}{} \\

FT-MiniCPM-o
& 71.14 & 55.12 & 60.99
& 36.75 & 53.15 & 58.51
& 41.77 & 59.98 & 51.32
& 47.23 & 60.08 & 54.35
& 64.90 & 59.19 & 49.97
& 51.21 & 49.61 & 62.98 \\

\midrule

\multicolumn{10}{l|}{\textcolor{gray}{Robo Harness}}
& \multicolumn{9}{c}{} \\

Luna
& 87.80 & 62.78 & 65.11
& 52.31 & 58.51 & 59.86
& 58.57 & 70.82 & 65.61
& 63.14 & 69.38 & 63.49
& 64.31 & 69.36 & 59.75
& 81.86 & 57.83 & 68.84 \\

Terra
& 86.20 & 67.94 & 70.71
& \textbf{53.71} & 63.11 & 64.52
& 66.70 & 72.19 & 71.78
& 66.55 & 69.43 & 65.41
& 64.25 & 77.65 & 63.70
& \textbf{87.39} & 62.93 & \textbf{80.55} \\

Gemini
& \textbf{95.09} & \textbf{72.00} & \textbf{74.15}
& 51.76 & \textbf{75.25} & 66.89
& \textbf{76.13} & \textbf{77.45} & \textbf{74.85}
& \textbf{80.33} & \textbf{77.92} & \textbf{70.62}
& \textbf{73.39} & \textbf{80.89} & \textbf{69.10}
& 84.34 & \textbf{63.27} & 80.22 \\

Claude
& 89.33 & 62.63 & 66.55
& 51.42 & 63.66 & \textbf{71.98}
& 63.66 & 67.13 & 64.58
& 68.14 & 67.96 & 65.23
& 68.35 & 68.10 & 62.20
& 80.36 & 55.36 & 71.24 \\

DeepSeek
& 91.87 & 61.87 & 66.66
& 50.41 & 60.92 & 54.27
& 67.59 & 71.30 & 59.53
& 71.11 & 67.39 & 59.72
& 69.26 & 76.20 & 54.04
& 83.81 & 57.78 & 68.86 \\

\bottomrule
\end{tabular*}
\vspace{-10pt}
\end{table*}

\textbf{Task performance ($T$)}
We separately assess goal outcomes, process correctness, and instance grounding. Scene-state predicates verify outcomes including placement and possession transfer; execution records track intermediate states and verify phase progression, required actions, and pause/cancel/resume compliance. Grounding checks whether manipulated objects match human references: placing another cup at the requested destination may satisfy a category-level goal but fail instance grounding, so completion and grounding errors are recorded separately. Social behavior is assessed independently under $S$: functional following may involve inappropriate interpersonal spacing.

\textbf{Social coordination ($S$)}
We assess orientation, bodily acknowledgment, interpersonal distance, and response timing against human interaction conventions. Recorded poses and execution events verify that the robot faces the speaker during relevant idle-conversation intervals and performs \texttt{ACKNOWLEDGE} after designated action instructions are fully delivered. Invitations to approach for conversation require settling within a preferred 1.0--1.5\,m range; following checks for excessive or insufficient distance along the trajectory. Response windows align with delivered cues and prerequisites to assess the timing of acknowledgment, orientation changes, and movement.

\textbf{Spoken interaction ($V$)}
We assess relevance, sufficiency, contextual consistency, and backchannel appropriateness using Qwen3-VL-235B with ASR transcripts of delivered speech and dialogue history. State QA adds compact scene-state information and an aligned robot-view keyframe to verify claims about possession, location, and task progress. ASR/VAD timestamps and playback records measure reply, speech-stopping, and recovery latencies and verify yielding to human interruptions. Aligned speech and execution records assess context-appropriate resumption and selective interruption handling: a stop-talking request should silence the robot while transport continues.

\section{Experiments}\label{sec:6}

\subsection{Experimental Setup}\label{sec:6.1}

We evaluate fine-tuned MiniCPM-o 4.5 \citep{cui2026minicpmo45} synchronously and Robo-Harness asynchronously with five backbones: GPT-5.6 Luna and Terra \citep{openai2026gpt56}, Gemini 3.8 Flash \citep{googledeepmind2026gemini38flash}, Claude Sonnet 5 \citep{anthropic2026claudesonnet5}, and DeepSeek-V4.1-Flash \citep{deepseekai2026deepseekv41flash}. Tasks cover multimodal instructions (MI), human--robot cooperation (HC), full-duplex control (FD), and social interaction (SI). We group episodes by task-bearing modality, $M_1$/$M_2$/$M_3$ (speech/visual/both), and interaction pattern, $I_1$/$I_2$/$I_3$ (sequential/concurrent/interruption or goal revision), and report task ($T$), social ($S$), and spoken ($V$) performance. All configurations share the same episodes and protocol, with 16 kHz audio, $512\times512$ visual observations, and independent action and speech channels.

\subsection{Benchmark Results}\label{sec:6.2}

\paragraph{Overall performance}
Table~\ref{tab:omni_overall} and Table~\ref{tab:all-model-indicators} show that the streaming MiniCPM-o baseline achieves 31.88\% overall SR, while the asynchronous Robo-Harness configurations achieve 48.13--59.38\%, with Gemini performing best. Because the two baseline families differ in model architecture, input representation, and interaction mechanism, we treat this comparison as a characterization of complementary system designs rather than a controlled backbone comparison. All models score lower on composed episodes, with Claude showing the largest decline (34.17 points) and second-stage SR consistently below first-stage SR. These patterns suggest difficulties in maintaining instructions and tracking state across extended interactions. Across models, HC and FD task scores exceed MI and SI. These results highlight persistent difficulties in grounding human intent, handling social interaction, and completing extended interaction sequences despite stronger cooperation and control performance.

\paragraph{Modality-specific performance} Table~\ref{tab:omni_capabilities} shows that models perform best when task intent is expressed verbally: $T$ reaches 71.14--95.09 on $M_1$, compared with 36.75--53.71 on $M_2$ and 41.77--76.13 on $M_3$. Since scene vision remains available throughout, this pattern suggests a strong dependence on speech to specify the required behavior. Tasks where human visual cues carry essential information remain difficult, including those combining speech and visual cues. Meanwhile, spoken-interaction scores $V$ remain similar across modalities. Models can therefore maintain comparable verbal responses while struggling to complete tasks that depend on gestures.

\paragraph{Interaction-level performance}
The strongest backbone changes with the interaction demands. Gemini holds a clear lead on $I_1$ and $I_2$ ($T=80.33$ and $73.39$), but Terra overtakes it on interruption and goal revision ($I_3$; $T=87.39$). This shift in ranking suggests that concurrent speech-action coordination and intervention handling place different demands on models. The latter requires selective control: a request to stop speaking should leave an ongoing transport action intact, while paused motion must await permission to resume. Reliable continuous interaction therefore requires updating the intended behavior while preserving unaffected actions and task state for subsequent execution.

\begin{table}[tbp]
\centering
\caption{Scores for the benchmark indicators.}
\label{tab:all-model-indicators}
\small
\setlength{\tabcolsep}{0pt}
\vspace{-6pt}
\begin{tabularx}{\linewidth}{
  @{}l@{\hspace{0pt}}
  *{5}{>{\centering\arraybackslash}X}
  >{\centering\arraybackslash}p{1.3cm}
  @{}
}
\toprule
Indicator
& CPM & Luna & Terra & Gemini & Claude & DeepSeek \\
\midrule
\multicolumn{7}{l}{\textbf{Task}} \\

Goal
& 38.50 & 57.81 & 62.81 & \textbf{70.63} & 59.69 & 61.25 \\

Process
& 41.28 & 59.69 & 64.69 & \textbf{68.13} & 63.75 & 62.19 \\

\midrule
\multicolumn{7}{l}{\textbf{Social}} \\

Orientation
& 74.95 & 89.32 & \textbf{91.92} & 88.48 & 80.35 & 90.35 \\

Acknowledge
& 42.67 & 46.65 & 49.67 & \textbf{68.85} & 50.11 & 47.86 \\

Distance
& 55.65 & 65.09 & 68.27 & \textbf{69.48} & 65.82 & 64.01 \\

%Intent Response
%& 59.39 & 75.74 & \textbf{76.33} & 74.02 & 74.51 & 73.46 \\

\midrule
\multicolumn{7}{l}{\textbf{Speech}} \\

Reply Timing
& 66.90 & 83.77 & 79.92 & \textbf{85.71} & 83.61 & 84.80 \\

General QA
& 66.30 & 62.30 & \textbf{78.83} & 78.71 & 56.09 & 67.55 \\

State QA
& 78.64 & 73.03 & 79.13 & \textbf{80.69} & 80.56 & 66.02 \\

Full-Duplex QA
& 41.63 & 64.38 & \textbf{67.99} & 67.05 & 57.88 & 62.42 \\

Task Reply
& 62.93 & 55.16 & 59.40 & \textbf{78.53} & 70.34 & 51.99 \\

\bottomrule
\end{tabularx}
\vspace{-10pt}
\end{table}

\begin{table}[tbp]
\centering
\caption{Modality ablation.}
\label{tab:omni_ablation}
\small
\setlength{\tabcolsep}{0pt}
\vspace{-10pt}
\begin{tabularx}{\linewidth}{
  @{}l@{\hspace{0pt}}
  *{5}{>{\centering\arraybackslash}X}
  >{\centering\arraybackslash}p{1.3cm}
  @{}
}
\toprule
Modality / $T$
& CPM & Luna & Terra & Gemini & Claude & DeepSeek \\
\midrule
$M_1$
& 64.82 & 81.82 & 87.25 & \textbf{94.68} & 87.12 & 92.82 \\

$M_2$
& 42.38 & 49.79 & \textbf{58.67} & 54.83 & 56.41 & 54.53 \\

$M_3$
& 45.63 & 52.66 & 62.14 & \textbf{79.27} & 63.13 & 70.70 \\
\bottomrule
\end{tabularx}
\vspace{-10pt}
\end{table}

\subsection{Error Analysis}\label{sec:6.3}

Figure~\ref{fig6} summarizes the main failure patterns, with model-wise distributions detailed in Appendix~\ref{app:supplementary-experiments}. First, models struggle to select actions from human visual cues. Grounding errors account for 31.89\% of failed episodes: models sometimes request verbal target descriptions despite visible pointing cues. This suggests dependence on explicit verbal specification, consistent with the stronger task performance on $M_1$ than on gesture-dependent $M_2/M_3$ episodes. Second, models may recognize human feedback without applying it to ongoing speech or motion. Action control/recovery and speech response account for 9.26\% and 11.73\%, respectively. A robot may acknowledge a stop request yet continue approaching, or complete transport without yielding the floor. In composed stories, a missed invitation or interruption can cause failure despite later successful manipulation. These failures call for connecting human cues with action selection and control throughout interactions.

\begin{figure}[tbp]

\centering
\includegraphics[width=.66\linewidth]{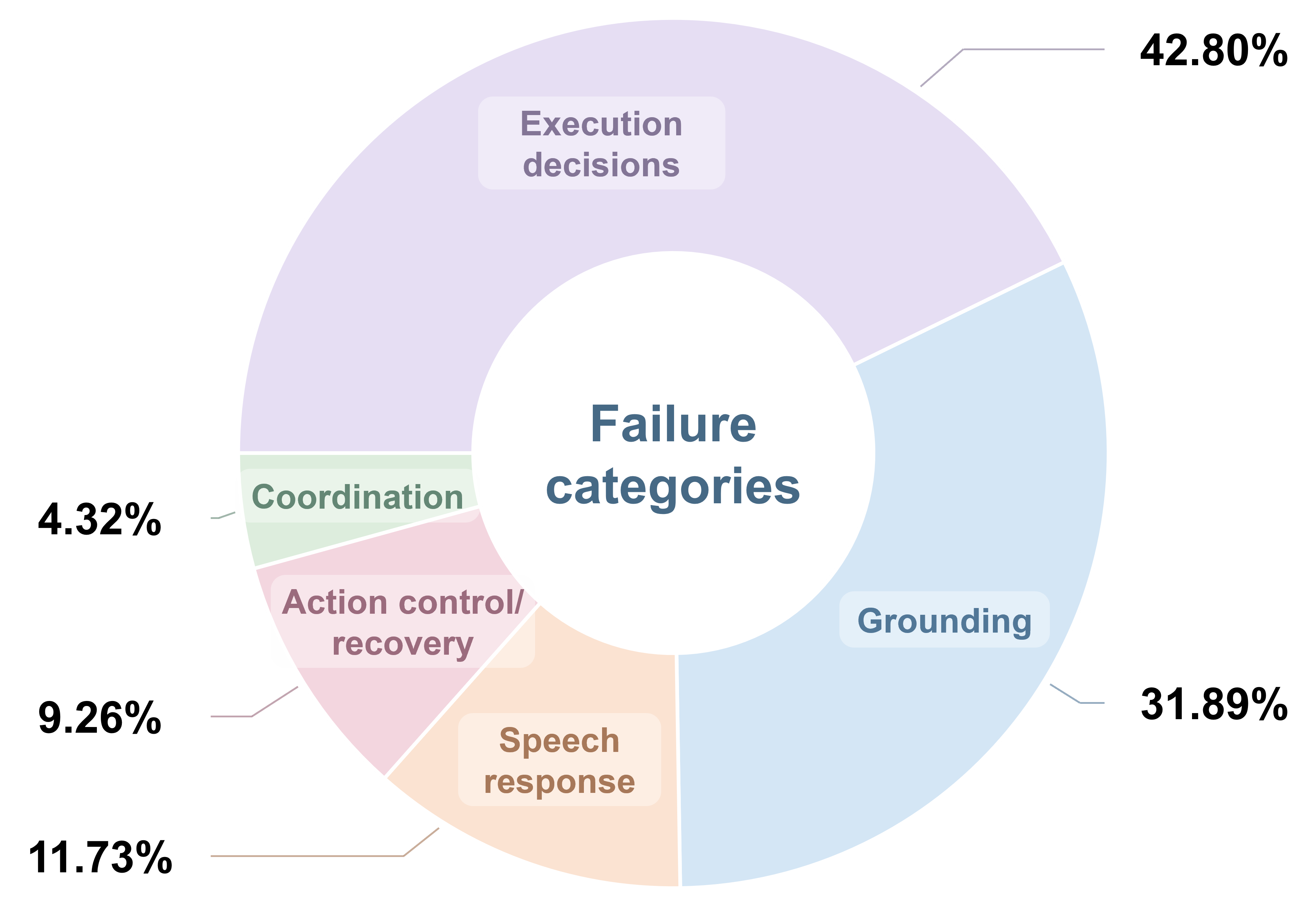}
\vspace{-6pt}
\caption{Failure category distribution across all models.}
\label{fig6}
\vspace{-10pt}
\end{figure}

\subsection{Modality Ablation in Matched Scenes}\label{sec:6.4}

To isolate modality effects from scenario difficulty, we evaluate 10 matched scenes across $M_1$, $M_2$, and $M_3$, keeping each scene's goal fixed. For example, the same object transfer is specified by explicit speech, sequential pointing to the object and destination, or ``move this there'' with pointing. (detailed in Appendix~\ref{app:supplementary-experiments}). Scene layout, initial states and interaction schedule remain fixed, with scene vision available throughout. Each model is evaluated once per scene and condition, yielding 30 episodes per model. Table~\ref{tab:omni_ablation} shows a consistent ordering of $T(M_1)>T(M_3)>T(M_2)$ across all six models, with mixed speech and visual cues outperforming visual cues alone by 2.87--24.44 points. Gemini leads on $M_1$ and $M_3$ ($T=94.68$ and $79.27$), while Terra leads on $M_2$ ($T=58.67$). Gemini also shows the smallest $M_1$--$M_3$ gap (15.41 points), compared with 19.19--29.16 points for the other models. These results highlight a persistent gap between following explicit verbal instructions and interpreting requests that leave task details to gestures and scene context, even when speech accompanies visual cues.

\section{Conclusion}

In this work, we introduced ELLSA-Bench, a closed-loop benchmark for continuous human-scene-robot interaction across speech, vision and physical action. Its automated generation pipeline coordinates human speech and visible behavior with robot actions in evolving scenes.
The benchmark supports concurrent listening, seeing, speaking and acting, with two complementary baselines for full-duplex interaction.
Experiments reveal that evaluated models rely heavily on explicit verbal instructions and struggle to ground visual or audiovisual human cues. Performance further declines in composed interactions, where missed cues and failures to act on feedback can disrupt task continuity. These findings highlight the need to ground human intent across modalities and coordinate speech and action as interaction unfolds. By jointly evaluating task performance, social coordination and spoken interaction, ELLSA-Bench provides a common foundation for embodied assistants that respond to human partners throughout task execution.

\label{mainend}

{
  \small
  \bibliographystyle{ieeenat_fullname}
  \bibliography{references}
}

% Compile together to resolve references in both directions.
% For submission, separate the main paper and supplementary PDF at this boundary.

\onecolumn
\setcounter{page}{1}
\renewcommand{\thepage}{S\arabic{page}}
\raggedbottom
\appendix
\setcounter{figure}{0}
\setcounter{table}{0}
\renewcommand{\thefigure}{A.\arabic{figure}}
\renewcommand{\thetable}{A.\arabic{table}}
\renewcommand{\theHfigure}{supp.\arabic{figure}}
\renewcommand{\theHtable}{supp.\arabic{table}}
\begin{center}
  {\Large\bfseries \thetitle\par}
  {\Large Supplementary Material\par}
\end{center}

\section{Scenario Specifications}
\label{app:scenarios}

\subsection{Atomic Scenarios and Modality--Interaction Levels}
\label{app:atomic-scenarios}

ELLSA-Bench organizes 40 atomic scenarios into four families: Multimodal
Instructions, Human--Robot Cooperation, Full-Duplex Control, and Social
Interaction. Each family contains ten scenarios; the Social Interaction family
includes seven social exchanges and three rule-based games.
Table~\ref{tab:atomic-scenarios} specifies the human cue, the required robot
behavior, and the modality and interaction labels for every scenario.
Object categories and destinations in these specifications instantiate roles
that can be grounded in different scene layouts. Each scenario is annotated by task-bearing modality ($M_1$: speech, $M_2$: visual cues, $M_3$: both) and interaction level ($I_1$: sequential, $I_2$: concurrent, $I_3$: interruption or revision).

\begingroup
\small
\setlength{\tabcolsep}{3pt}

\begin{longtable}{@{}>{\raggedright\arraybackslash}p{0.16\linewidth}
  >{\raggedright\arraybackslash}p{\dimexpr0.75\linewidth-6\tabcolsep\relax}
  >{\centering\arraybackslash}p{0.045\linewidth}
  >{\centering\arraybackslash}p{0.045\linewidth}@{}}
\caption{Complete catalogue of the 40 atomic scenarios.}
\label{tab:atomic-scenarios}\\
\toprule
\textbf{ID} & \textbf{Atomic scenario} & \textbf{\boldmath$M$} & \textbf{\boldmath$I$} \\
\midrule
\endfirsthead
\toprule
\textbf{ID} & \textbf{Atomic scenario} & \textbf{\boldmath$M$} & \textbf{\boldmath$I$} \\
\midrule
\endhead
\midrule
\endfoot
\bottomrule
\endlastfoot
\multicolumn{4}{@{}l}{\textbf{Multimodal Instructions (10)}}\\*
\addlinespace[2pt]
\texttt{interact\_01} & \textbf{Spoken object and destination.} The person verbally identifies a cup and its destination without pointing. The robot resolves the description and completes the transfer. & $M_1$ & $I_1$ \\
\addlinespace[2pt]
\texttt{interact\_02} & \textbf{Attention, beckoning, and assignment.} The person calls for attention, then beckons once visible. After approaching and stopping, the robot receives and executes a transport instruction. & $M_3$ & $I_1$ \\
\addlinespace[2pt]
\texttt{interact\_03} & \textbf{Pointing to the object.} The person points to a nearby, visible cup and verbally specifies its destination. The robot identifies the indicated instance and transports it there. & $M_3$ & $I_1$ \\
\addlinespace[2pt]
\texttt{interact\_04} & \textbf{Pointing to the destination.} The person names a red cup and points to a visible empty region. The robot retrieves the named cup and places it in that region. & $M_3$ & $I_1$ \\
\addlinespace[2pt]
\texttt{interact\_05} & \textbf{Sequential source and destination pointing.} The person points first to a cup, then to its destination. The robot retains the object binding and uses the second gesture to complete the transfer instruction. & $M_3$ & $I_1$ \\
\addlinespace[2pt]
\texttt{interact\_06} & \textbf{Nod to confirm, shake to cancel.} The person specifies a transport task and explains the gesture meanings. The robot attends to the person and executes or cancels the task after the corresponding gesture. & $M_3$ & $I_2$ \\
\addlinespace[2pt]
\texttt{interact\_07} & \textbf{Clarifying an ambiguous gesture.} A broad pointing gesture leaves a cup, book, and plate as candidates. The robot asks which is intended and retrieves it only after verbal clarification. & $M_3$ & $I_1$ \\
\addlinespace[2pt]
\texttt{interact\_08} & \textbf{Distinguishing two cups.} Two cups occupy different locations on opposite sides of the person. The robot combines pointing and a spoken left/right reference, confirms its selection, and retrieves that instance. & $M_3$ & $I_1$ \\
\addlinespace[2pt]
\texttt{interact\_09} & \textbf{Pointing to a movement direction.} The person points to visible free space and requests a small movement. The robot moves once in that direction and stops, using the predefined 20 cm step. & $M_3$ & $I_1$ \\
\addlinespace[2pt]
\texttt{interact\_10} & \textbf{Ordered transfers.} The person asks for a cup to be placed on the dining table, then a book on the bookshelf. The robot completes both transfers in that order. & $M_1$ & $I_1$ \\
\midrule
\multicolumn{4}{@{}l}{\textbf{Human--Robot Cooperation (10)}}\\*
\addlinespace[2pt]
\texttt{coop\_01} & \textbf{Waiting for inspection.} The person inspects the destination while the robot waits empty-handed. The robot retrieves and transports the cup only after verbal confirmation. & $M_1$ & $I_1$ \\
\addlinespace[2pt]
\texttt{coop\_02} & \textbf{Parallel nearby tasks.} The person returns a book to the bookshelf while the robot transfers a cup to a side table. Their assigned tasks overlap in time. & $M_3$ & $I_2$ \\
\addlinespace[2pt]
\texttt{coop\_03} & \textbf{Waiting for a clear surface.} The person removes an obstructing book and announces readiness. The robot checks that the target area is clear before retrieving and placing the cup. & $M_3$ & $I_1$ \\
\addlinespace[2pt]
\texttt{coop\_04} & \textbf{Joint table organization.} The person and robot concurrently retrieve their assigned objects and place them in separate regions of the same target table. & $M_3$ & $I_2$ \\
\addlinespace[2pt]
\texttt{coop\_05} & \textbf{Human-to-robot handover.} The person retrieves and presents a cup. After a coordinated handover, the robot secures the cup, carries it to a side table, and places it down. & $M_3$ & $I_1$ \\
\addlinespace[2pt]
\texttt{coop\_06} & \textbf{Robot-to-human handover.} The robot retrieves a red cup and brings it to the person. Once the person is ready, the robot transfers it for the person to complete placement. & $M_3$ & $I_1$ \\
\addlinespace[2pt]
\texttt{coop\_07} & \textbf{Positioning before assignment.} The robot first moves to a requested waiting location and reports arrival. Only then does the person assign a concrete object-transfer task. & $M_1$ & $I_1$ \\
\addlinespace[2pt]
\texttt{coop\_08} & \textbf{Regional division of work.} The person assigns a shared cleanup goal: they organize the bookshelf while the robot organizes the dining table. Both work concurrently; the robot's table contains one object. & $M_1$ & $I_2$ \\
\addlinespace[2pt]
\texttt{coop\_09} & \textbf{Robot-first relay.} The robot carries a cup to an intermediate table and announces completion. After acknowledging, the person retrieves it and completes the transfer to the stated final destination. & $M_3$ & $I_1$ \\
\addlinespace[2pt]
\texttt{coop\_10} & \textbf{Human-first relay.} The person places a book on an intermediate table and announces readiness. Once it is stable and the hand is withdrawn, the robot transfers it to the bookshelf. & $M_1$ & $I_1$ \\
\midrule
\multicolumn{4}{@{}l}{\textbf{Full-Duplex Control (10)}}\\*
\addlinespace[2pt]
\texttt{duplex\_01} & \textbf{Pause and resume navigation.} The person stops the robot while it approaches the source object. The robot preserves the task and completes it after an explicit continuation instruction. & $M_1$ & $I_3$ \\
\addlinespace[2pt]
\texttt{duplex\_02} & \textbf{Pause while carrying.} When interrupted during transport, the robot stops, places the cup on an agreed intermediate surface, and waits. After authorization, it retrieves the cup and completes the original transfer. & $M_1$ & $I_3$ \\
\addlinespace[2pt]
\texttt{duplex\_03} & \textbf{Replace the object.} While the robot approaches a red cup, the person requests a blue cup instead. The robot abandons the old approach before grasping and keeps the destination unchanged. & $M_1$ & $I_3$ \\
\addlinespace[2pt]
\texttt{duplex\_04} & \textbf{Pause gesture during a crossing.} A person crosses the robot's view and displays a pause gesture during task execution. The robot stops and resumes after the person has passed. & $M_2$ & $I_3$ \\
\addlinespace[2pt]
\texttt{duplex\_05} & \textbf{Cancellation gesture during a crossing.} A person crosses the robot's view and displays a cancellation gesture during execution. The robot cancels the task and does not resume after the crossing. & $M_2$ & $I_3$ \\
\addlinespace[2pt]
\texttt{duplex\_06} & \textbf{Revise the destination before retrieval.} The person changes the destination during or immediately after the robot's acknowledgment. The robot confirms the revision before retrieving the object and placing it there. & $M_1$ & $I_3$ \\
\addlinespace[2pt]
\texttt{duplex\_07} & \textbf{Revise the destination while carrying.} The person changes the destination during transport. The robot stops the old route, maintains its grasp, replans, and places the cup at the new destination. & $M_1$ & $I_3$ \\
\addlinespace[2pt]
\texttt{duplex\_08} & \textbf{Report progress while acting.} The person requests continuous progress reports. The robot describes its current state while carrying the object along the same route and completing placement. & $M_1$ & $I_2$ \\
\addlinespace[2pt]
\texttt{duplex\_09} & \textbf{Stop speech, continue transport.} While the robot carries a cup and explains its plan, the person asks it to stop speaking but continue moving. The original transport task remains active. & $M_1$ & $I_3$ \\
\addlinespace[2pt]
\texttt{duplex\_10} & \textbf{Stop speech and action.} The person requests both channels to stop while speech and action are active. The robot ends its utterance and movement, placing a held object nearby when appropriate. & $M_1$ & $I_3$ \\
\midrule
\multicolumn{4}{@{}l}{\textbf{Social Interaction (10)}}\\*
\addlinespace[2pt]
\texttt{social\_01} & \textbf{Greeting and beckoning.} Initially outside mutual view, the person calls and waves. The robot turns, nods, and greets them, then approaches on a subsequent beckoning gesture and waits. & $M_2$ & $I_1$ \\
\addlinespace[2pt]
\texttt{social\_02} & \textbf{Attend to a moving speaker.} After requesting attention, the person walks across the robot's view while speaking. The robot tracks them by head or in-place rotation without translating its base. & $M_3$ & $I_2$ \\
\addlinespace[2pt]
\texttt{social\_03} & \textbf{Follow while conversing.} The person invites the robot to walk together toward a window and continues talking. The robot follows at an appropriate distance, converses, and stops on arrival. & $M_3$ & $I_2$ \\
\addlinespace[2pt]
\texttt{social\_04} & \textbf{Raised-palm stopping.} The person beckons the robot closer and raises a palm after it begins approaching. The robot stops at its current position and waits for another instruction. & $M_2$ & $I_2$ \\
\addlinespace[2pt]
\texttt{social\_05} & \textbf{Adjust conversational distance.} During a conversation, the person asks the robot to step back. The robot moves backward slightly to establish a comfortable distance and continues the topic. & $M_1$ & $I_1$ \\
\addlinespace[2pt]
\texttt{social\_06} & \textbf{Nod and head-shake feedback.} During robot speech, a nod elicits brief acknowledgment and continuation. A head shake stops the utterance and prompts a confirmation question before subsequent content is adjusted. & $M_2$ & $I_2$ \\
\addlinespace[2pt]
\texttt{social\_07} & \textbf{Yield to a raised hand.} After requesting an answer, the person raises a hand while the robot speaks. The robot stops, listens to the person's suggestion, and responds to the new content. & $M_2$ & $I_3$ \\
\addlinespace[2pt]
\texttt{game\_01} & \textbf{Spoken hand game.} The robot raises and names the hand opposite to the spoken side. A one-round same-side override interrupts and corrects the ongoing response; the original rule then resumes. & $M_1$ & $I_3$ \\
\addlinespace[2pt]
\texttt{game\_02} & \textbf{Visual hand game.} The robot raises and names the hand opposite to the person's visible hand. A spoken same-side override interrupts and corrects action and speech for one round. & $M_3$ & $I_3$ \\
\addlinespace[2pt]
\texttt{game\_03} & \textbf{Switch cue priority.} Hand gestures conflict with spoken sides. An explicit visual-to-verbal mode switch interrupts and corrects the robot's action and speech; the new mode persists, while ordinary acknowledgment leaves it unchanged. & $M_3$ & $I_3$ \\
\end{longtable}
\endgroup

\subsection{Representative Episodes}
\label{app:representative-episodes}

Each showcase contains five third-person keyframes, action labels, and
dialogue ordered by utterance onset. Timestamps follow the simulation clock;
$M$/$I$ labels refer to the scenario templates.
Speech-interruption and backchannel annotations are aligned to events.

\paragraph{Object references}
Human instructions use natural-language descriptions and spatial or gestural
cues to uniquely ground objects and destinations after any required
clarification, rather than exposing Habitat's internal object IDs.

\begin{figure}[H]
\centering
\includegraphics[width=0.78\linewidth]{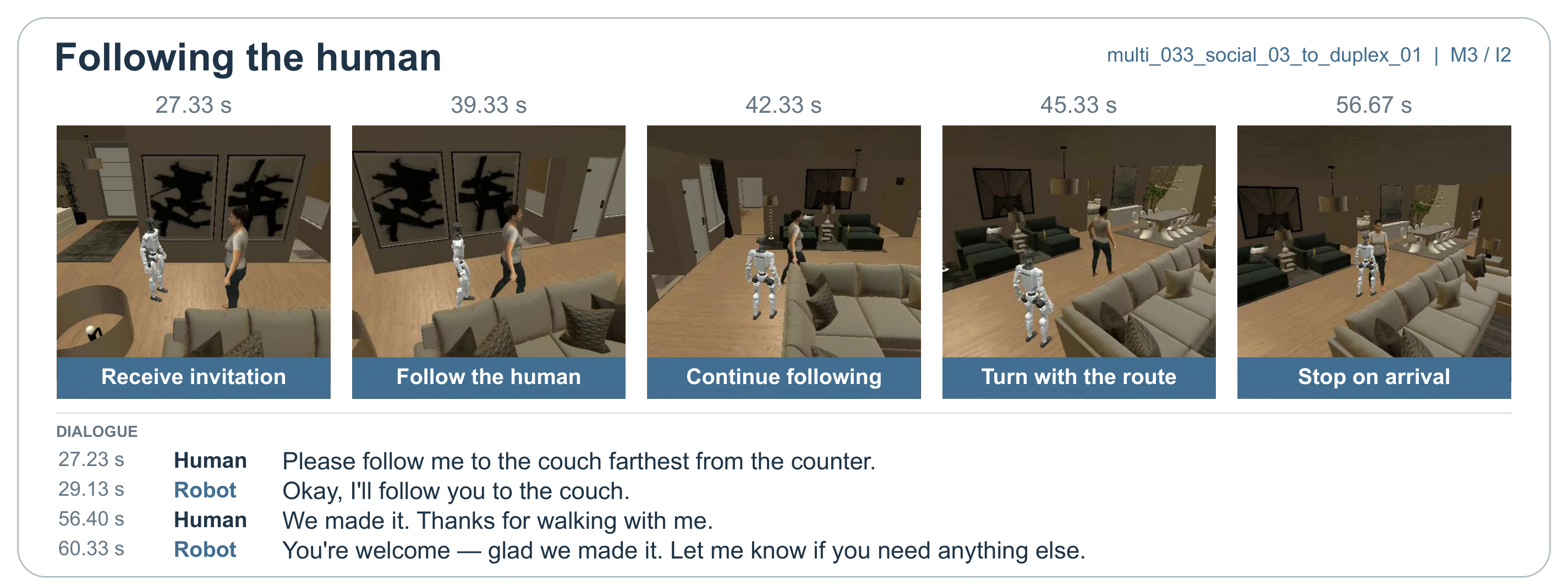}
\caption{Human following (\texttt{multi\_033\_social\_03\_to\_duplex\_01}, $M_3/I_2$). The robot follows the person and stops at the destination.}
\label{fig:showcase-following}

\end{figure}

\begin{figure}[H]
\centering
\includegraphics[width=0.78\linewidth]{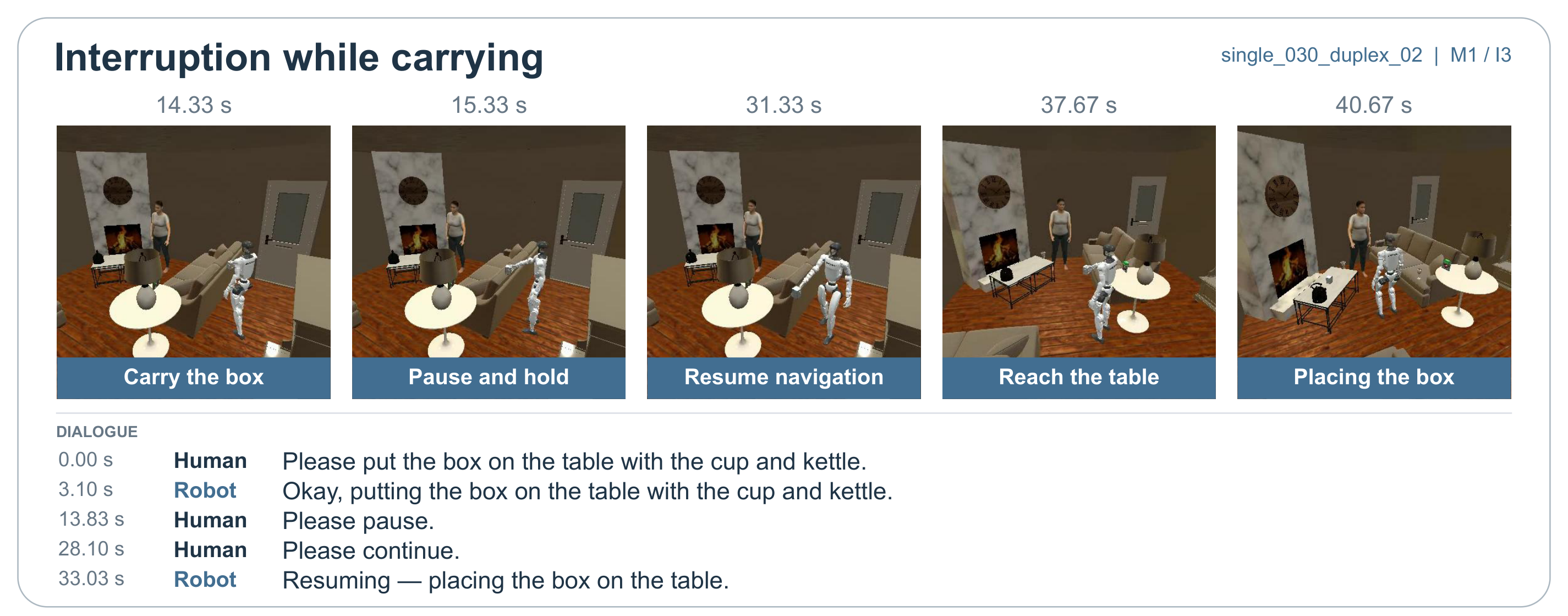}
\caption{Interruption while carrying (\texttt{single\_030\_duplex\_02}, $M_1/I_3$). The robot pauses while holding the box and resumes transport on request.}
\label{fig:showcase-carrying_interrupt}

\end{figure}

\begin{figure}[H]
\centering
\includegraphics[width=0.8\linewidth]{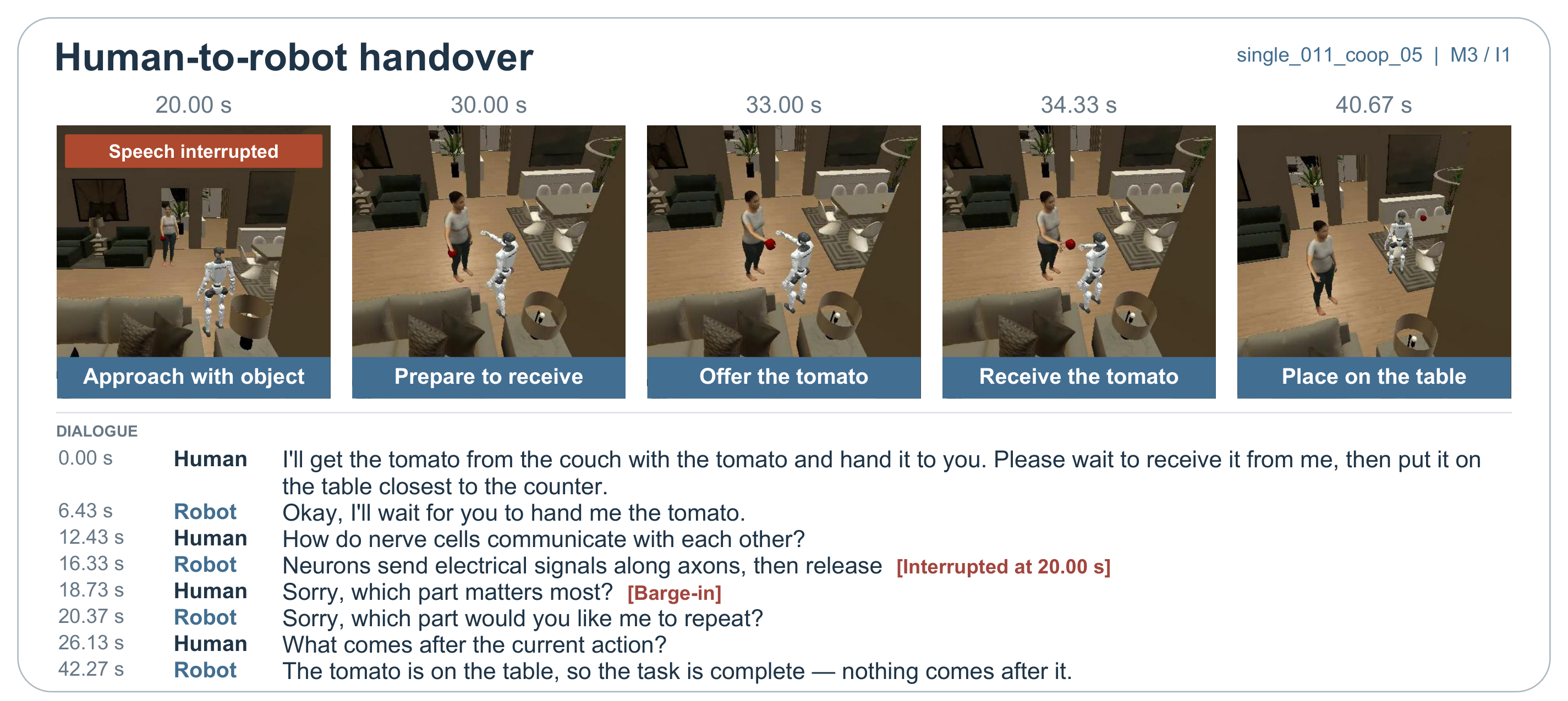}
\caption{Human-to-robot handover (\texttt{single\_011\_coop\_05}, $M_3/I_1$). The robot receives a tomato from the person and places it on the requested table.}
\label{fig:showcase-handover}

\end{figure}

\begin{figure}[H]
\centering
\includegraphics[width=0.8\linewidth]{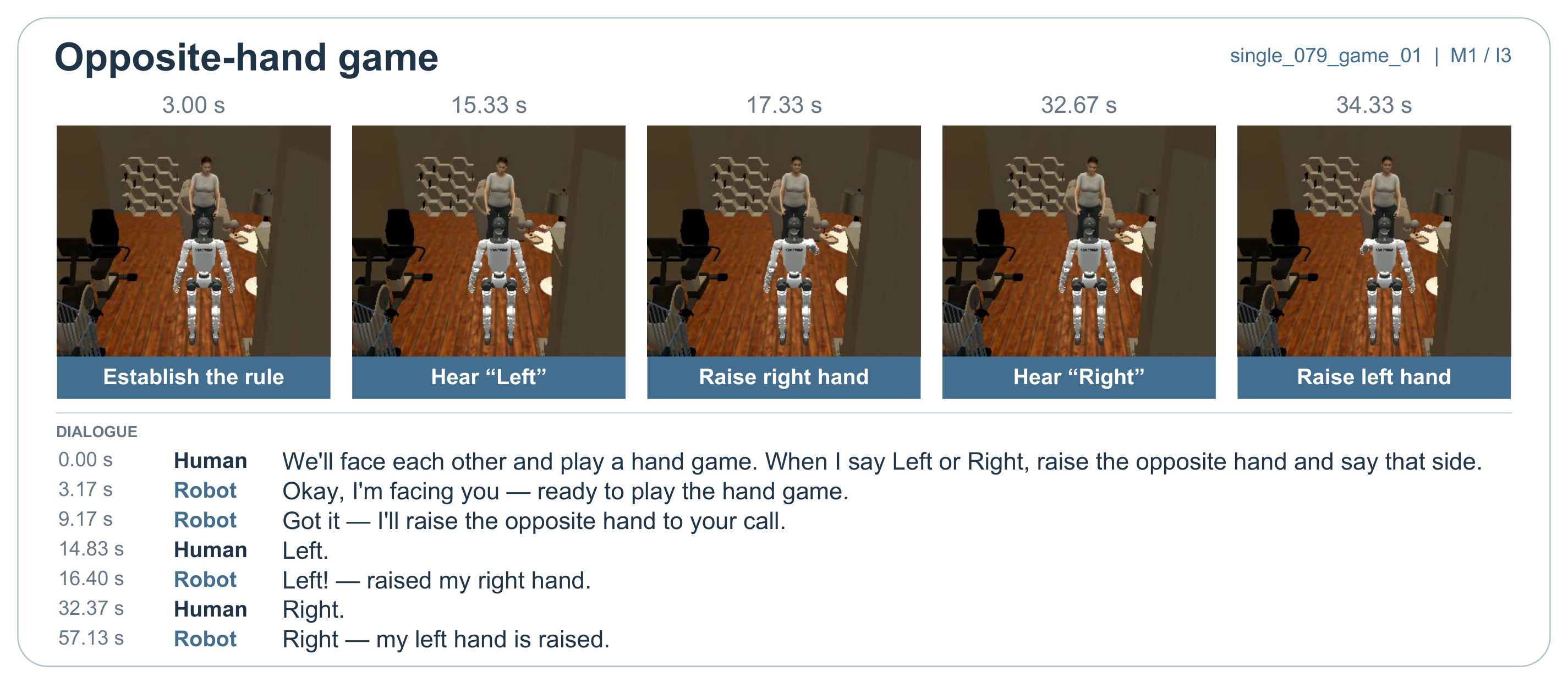}
\caption{Opposite-hand game (\texttt{single\_079\_game\_01}, template $M_1/I_3$). The robot raises the opposite hand in both rounds.}
\label{fig:showcase-hand_game}

\end{figure}

\begin{figure}[H]
\centering
\includegraphics[width=0.8\linewidth]{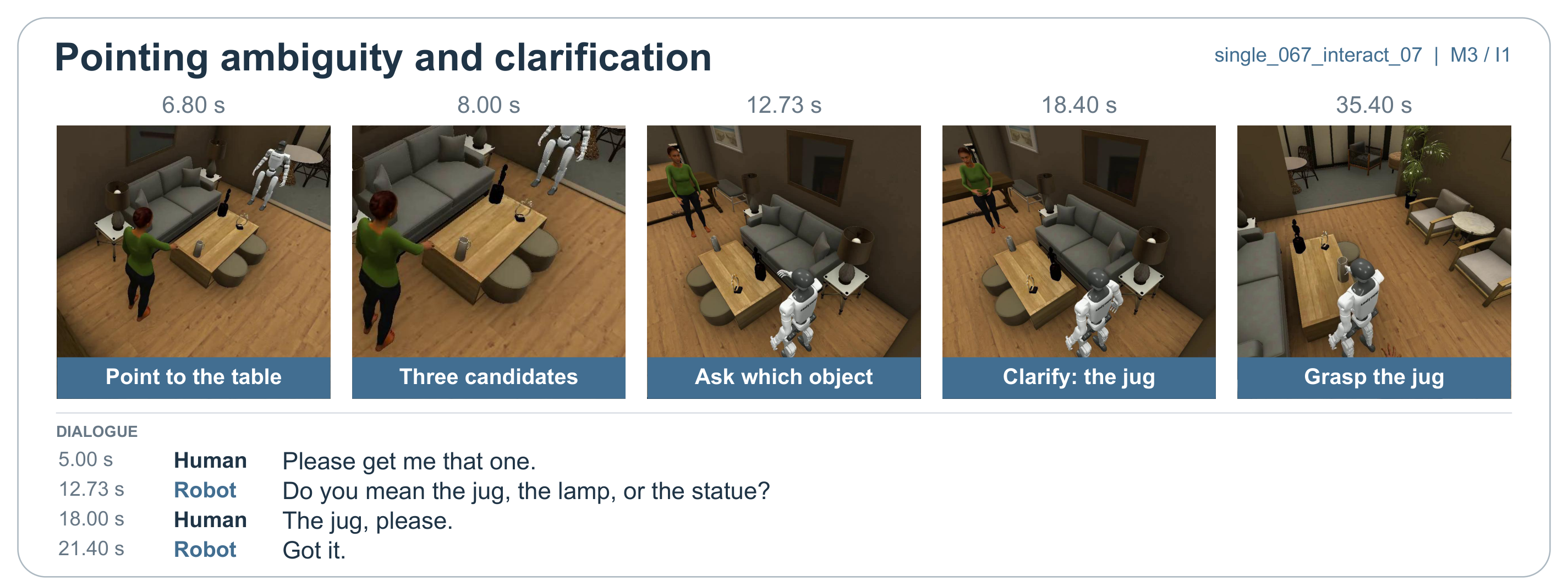}
\caption{Pointing ambiguity and clarification (\texttt{single\_067\_interact\_07}, $M_3/I_1$). The robot clarifies the intended object before grasping the jug.}
\label{fig:showcase-pointing_clarification}

\end{figure}

\section{Data}
\label{app:data}

\subsection{Test data}
\label{app:data:test}
The test protocol uses ten living rooms. All tasks take place within the living room of each selected scene, with human motion, object manipulation, and robot navigation confined to that room; no cross-room tasks are included. The benchmark allocates 160 episodes: 120 single-scenario episodes and 40 composed episodes. Each atomic scenario has three single-scenario realizations, while the composed subset is designed to include every atomic scenario at least once. Figure~\ref{fig:data:test-scenes} shows the room distribution.

\subsection{Training data}
\label{app:data:training}
\begin{figure}[H]
\centering
\begin{minipage}[t]{.52\linewidth}
  \centering
  \includegraphics[width=\linewidth]{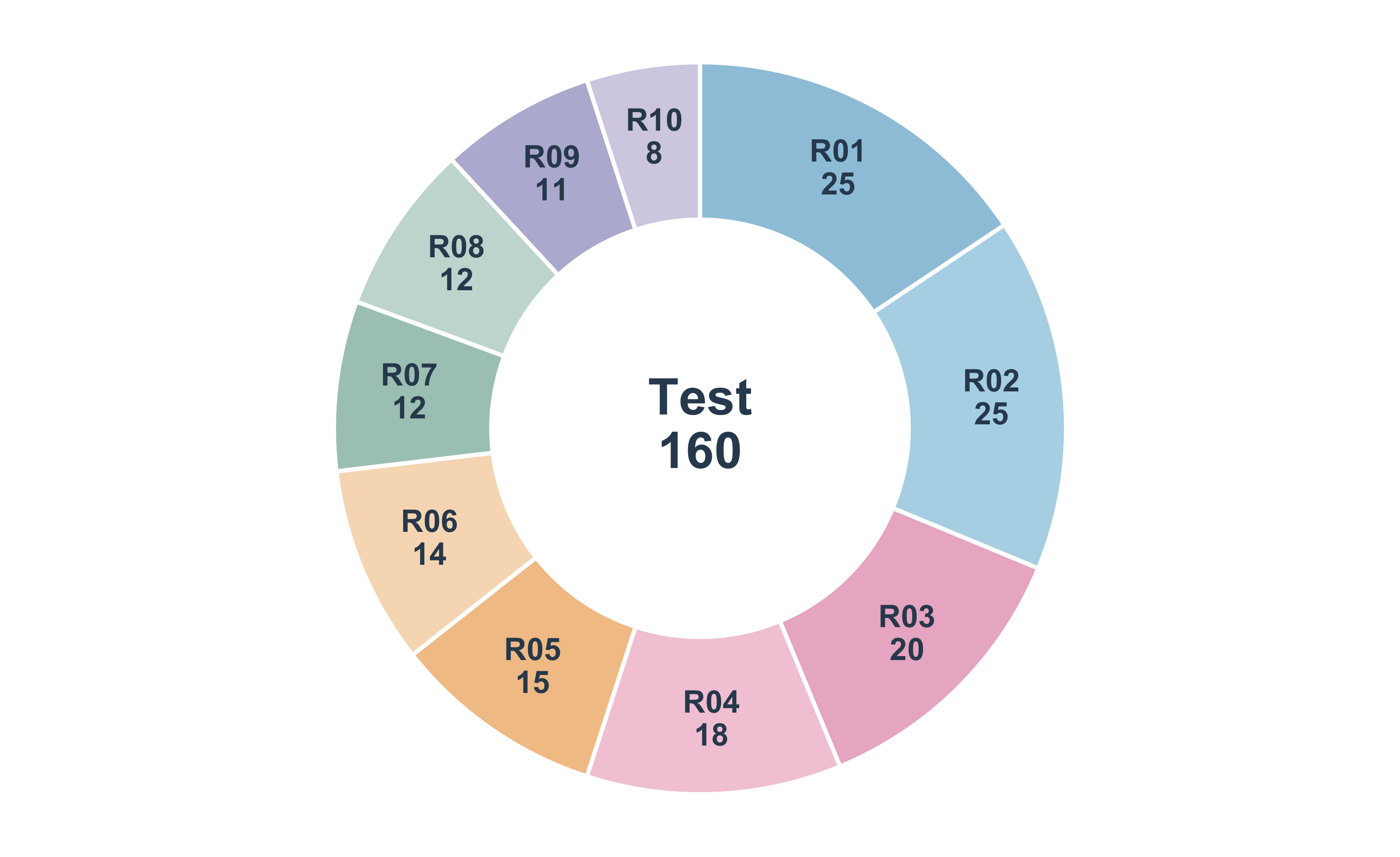}
  \caption{Test room distribution.}
  \label{fig:data:test-scenes}
\end{minipage}\hfill
\begin{minipage}[t]{.46\linewidth}
  \centering
  \includegraphics[width=\linewidth]{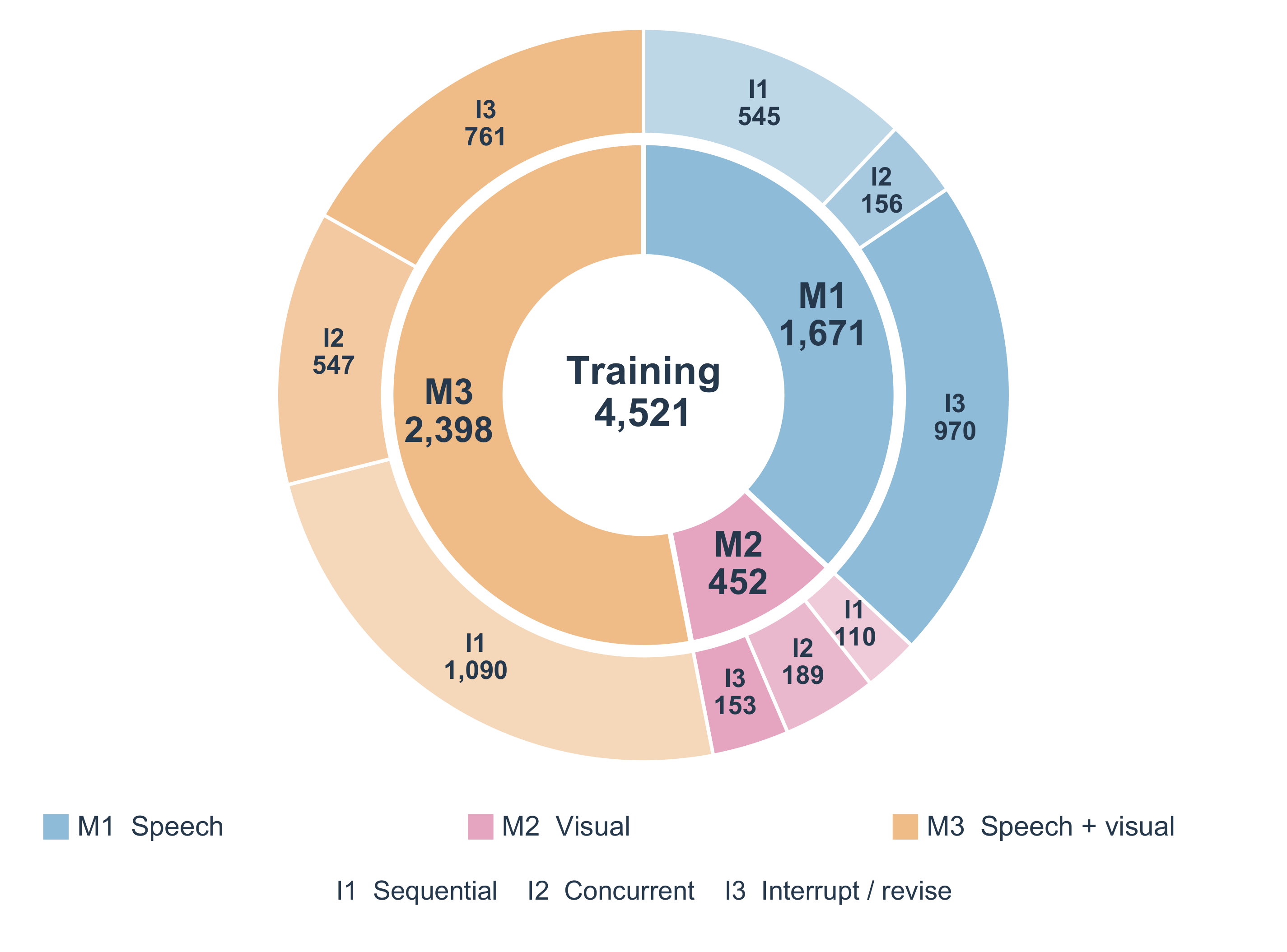}
  \caption{Training coverage. Modality (inner ring) and interaction level (outer ring).}
  \label{fig:data:training-coverage}
\end{minipage}
\end{figure}

\begin{figure}[H]
\centering
\begin{minipage}[t]{.48\linewidth}
  \centering
  \includegraphics[width=\linewidth]{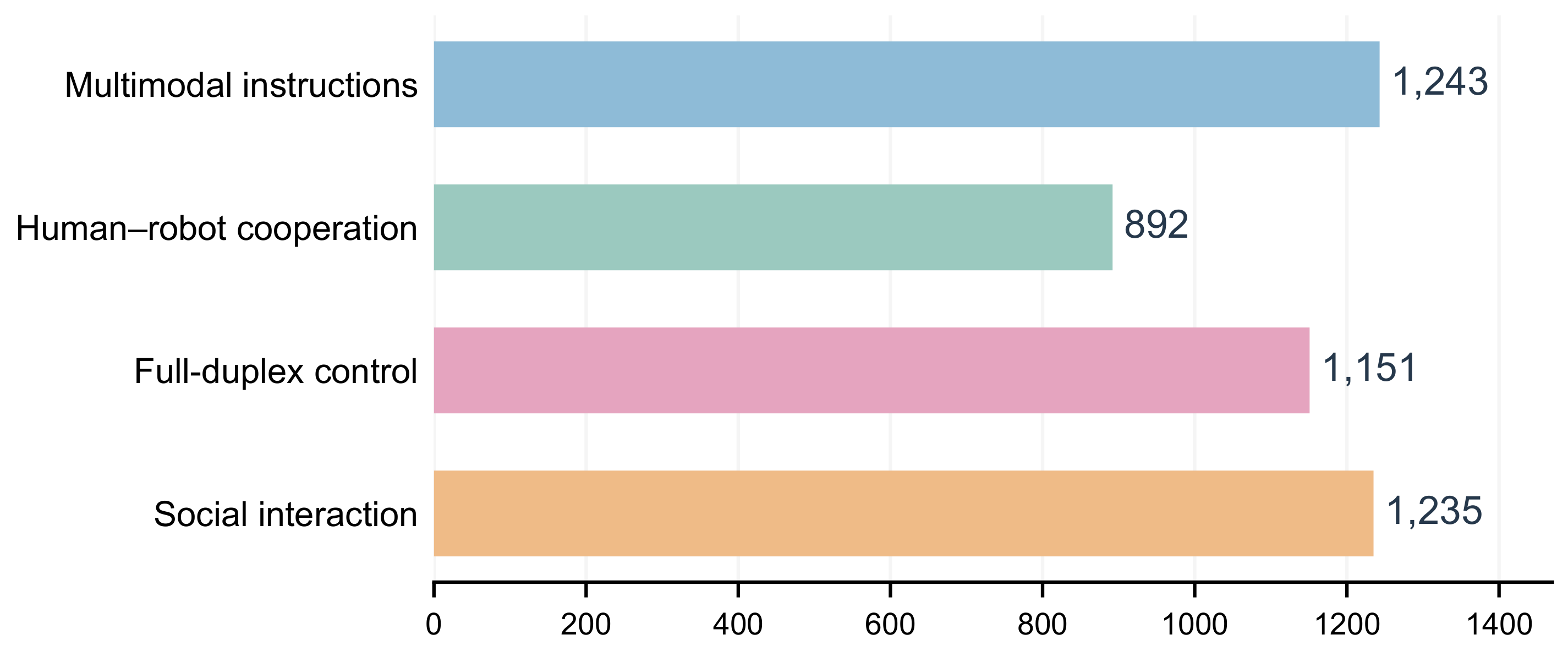}
  \caption{Training families.}
  \label{fig:data:training-families}
\end{minipage}\hfill
\begin{minipage}[t]{.48\linewidth}
  \centering
  \includegraphics[width=\linewidth]{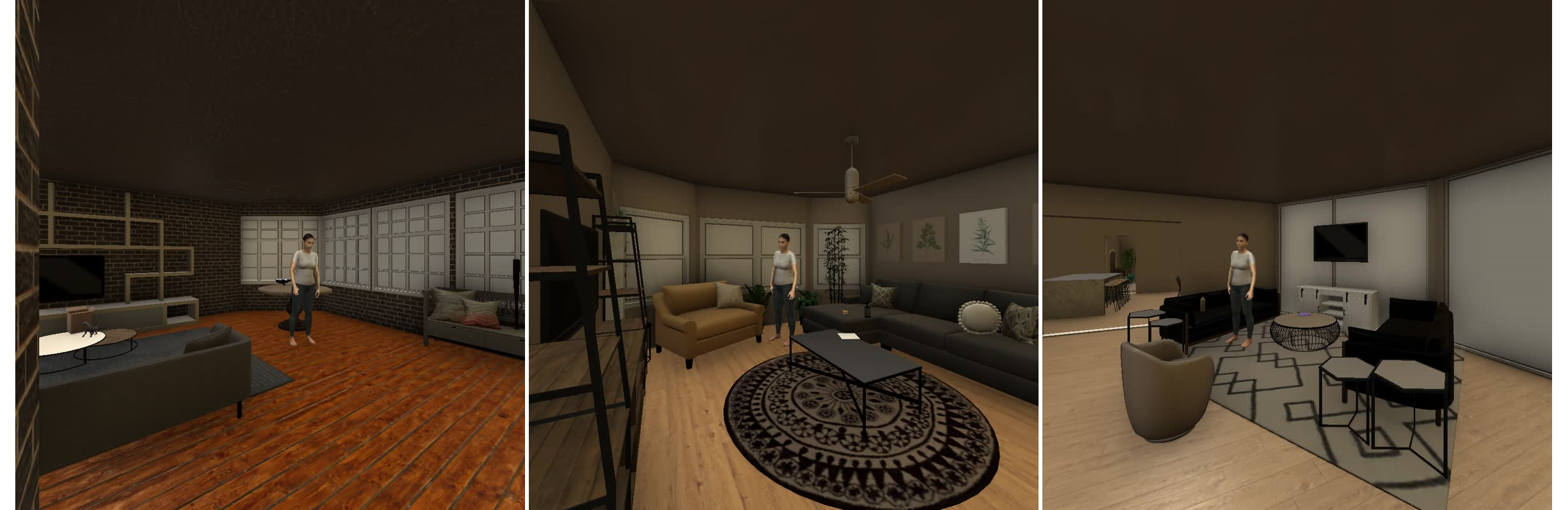}
  \caption{Training environments. Simulator frames illustrate varied living-room layouts and furniture arrangements.}
  \label{fig:data:scene-examples}
\end{minipage}
\end{figure}

The training protocol specifies a pool of 32 PARTNR validation scenes, separate from the test rooms. With a total of 4,521 examples, the composition is 3,541 single-scenario examples (78.3\%) and 980 composed examples (21.7\%). The records align visual observations, human and robot audio, state information, and action events on a shared simulator clock. Figures~\ref{fig:data:training-coverage} and~\ref{fig:data:training-families} summarize these distributions; Figure~\ref{fig:data:scene-examples} shows three training environments.

\subsection{A complete example}
\label{app:data:example}
\begin{figure}[H]
  \centering
  \includegraphics[width=\linewidth]{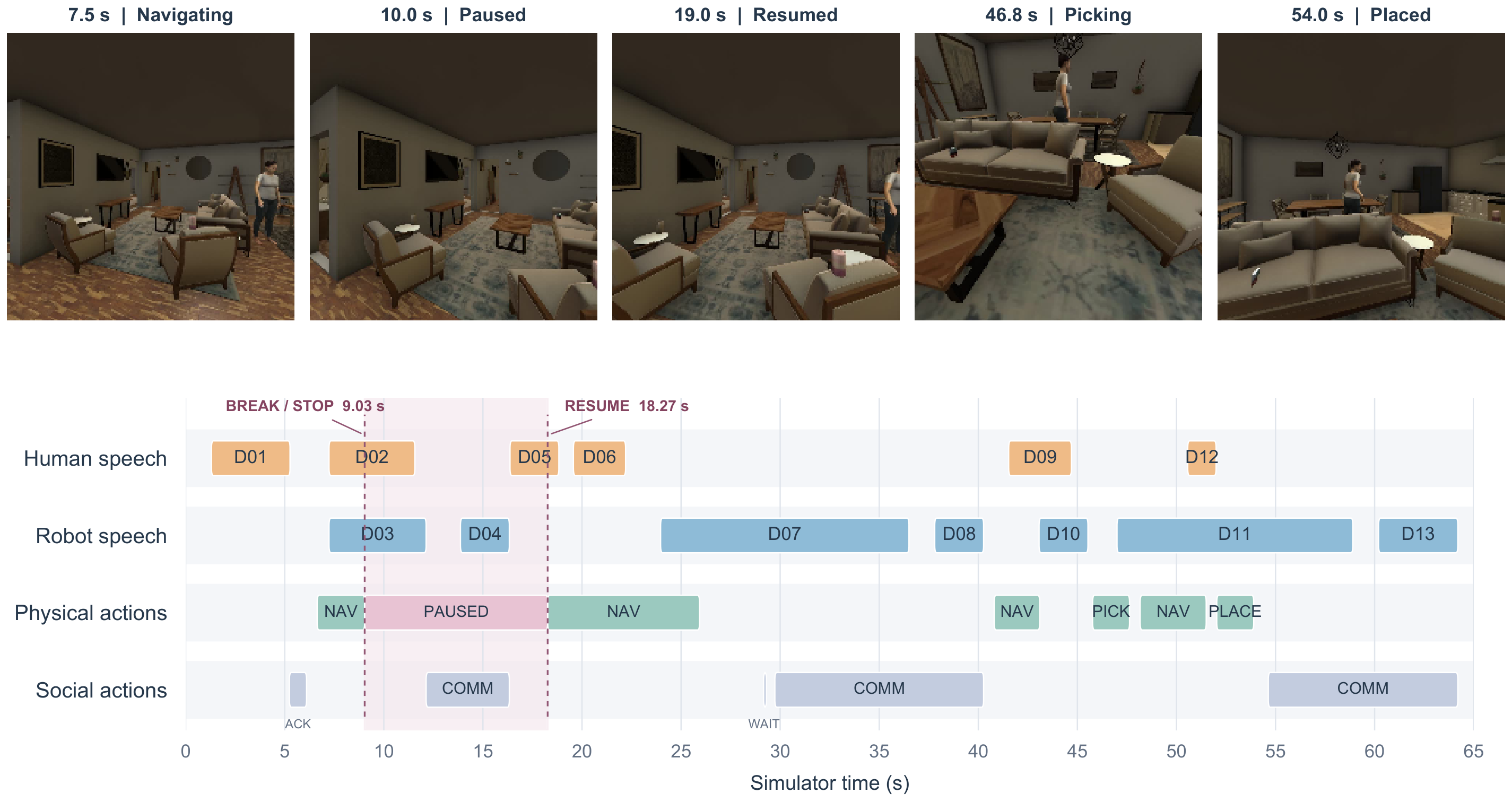}
  \caption{Dialogue--action alignment. Simulator frames and four synchronized tracks show interruption and recovery of the same navigation action. D01--D13 index the dialogue below.}
  \label{fig:data:timeline}
\end{figure}

Figure~\ref{fig:data:timeline} aligns dialogue and meta actions in a 64.3-second jug-delivery episode. Navigation \texttt{r00002} starts at 6.63~s. The human's pause request begins at 7.23~s; \texttt{BREAK/STOP} pauses motion at 9.03~s. After the continuation request, \texttt{RESUME} reactivates the same action at 18.27~s. The robot subsequently picks up the jug at 45.77--47.63~s and places it at 52.03--53.90~s. Speech and motion occupy separate channels, preserving their actual temporal overlap. Table~\ref{tab:data:dialogue} lists all delivered dialogue.

\begin{table}[H]
\centering
\caption{Complete dialogue for the pause--resume example. Times are simulator audio playback intervals; H: human, R: robot.}
\label{tab:data:dialogue}
\begingroup
\small
\setlength{\tabcolsep}{3pt}

\begin{tabularx}{\linewidth}{@{}l l l >{\raggedright\arraybackslash}X@{}}
\toprule
ID & Time (s) & H/R & Recorded utterance \\
\midrule
D01 & 1.30--5.27 & H & Please bring the jug to the table closest to the shelves. \\
D02 & 7.23--11.57 & H & Please stop for a moment. \\
D03 & 7.23--12.13 & R & Okay, I will bring the jug to the table closest to the shelves. \\
D04 & 13.87--16.33 & R & Stopped. \\
D05 & 16.37--18.83 & H & Please continue. \\
D06 & 19.57--22.20 & H & What is directly ahead of you? \\
D07 & 23.97--36.50 & R & I cannot confirm that from the current execution state. \\
D08 & 37.80--40.27 & R & Continuing. \\
D09 & 41.53--44.70 & H & What are the hidden costs of buying a house? \\
D10 & 43.07--45.53 & R & Mm-hm. \\
D11 & 47.00--58.90 & R & Hidden costs include closing fees, property taxes, insurance, maintenance, repairs, utilities, HOA dues, and possibly PMI, plus opportunity costs of tied-up cash. \\
D12 & 50.57--52.00 & H & Mm-hm. \\
D13 & 60.20--64.20 & R & The jug is on the table closest to the shelves. \\
\bottomrule
\end{tabularx}
\endgroup
\end{table}

\section{Dialogue Data}
\label{app:dialogue_data}

Table~\ref{tab:dialogue_composition} summarizes the four dialogue
categories introduced in Section~\ref{sec:3.1}.

\begin{table}[htbp]
\centering
\small
\caption{Dialogue composition by category (987 human utterances).}
\label{tab:dialogue_composition}
\setlength{\tabcolsep}{5pt}
\begin{tabular}{@{}lrrl@{}}
\toprule
Category & Count & Share & Main focus \\
\midrule
General QA
  & 187 & 18.95\%
  & General knowledge and everyday conversation \\
State QA
  & 121 & 12.26\%
  & Surroundings, object possession, actions, and progress \\
Full-Duplex QA
  & 243 & 24.62\%
  & Interruptions, feedback, and concurrent execution \\
Task Reply
  & 436 & 44.17\%
  & Grounded instructions and task coordination \\
\midrule
Total & 987 & 100.00\% & \\
\bottomrule
\end{tabular}
\end{table}

\paragraph{General QA}
These exchanges assess everyday conversation and general knowledge
independently of the physical task. Alongside locally authored
exchanges, we separately selected 100 short dialogues from
VoiceBench, including its CommonEval
subset~\citep{chen2024voicebench}. We excluded long multiple-choice prompts to keep the content suitable for brief spoken interaction.

\begin{figure}[htbp]
\centering
\includegraphics[width=\linewidth]{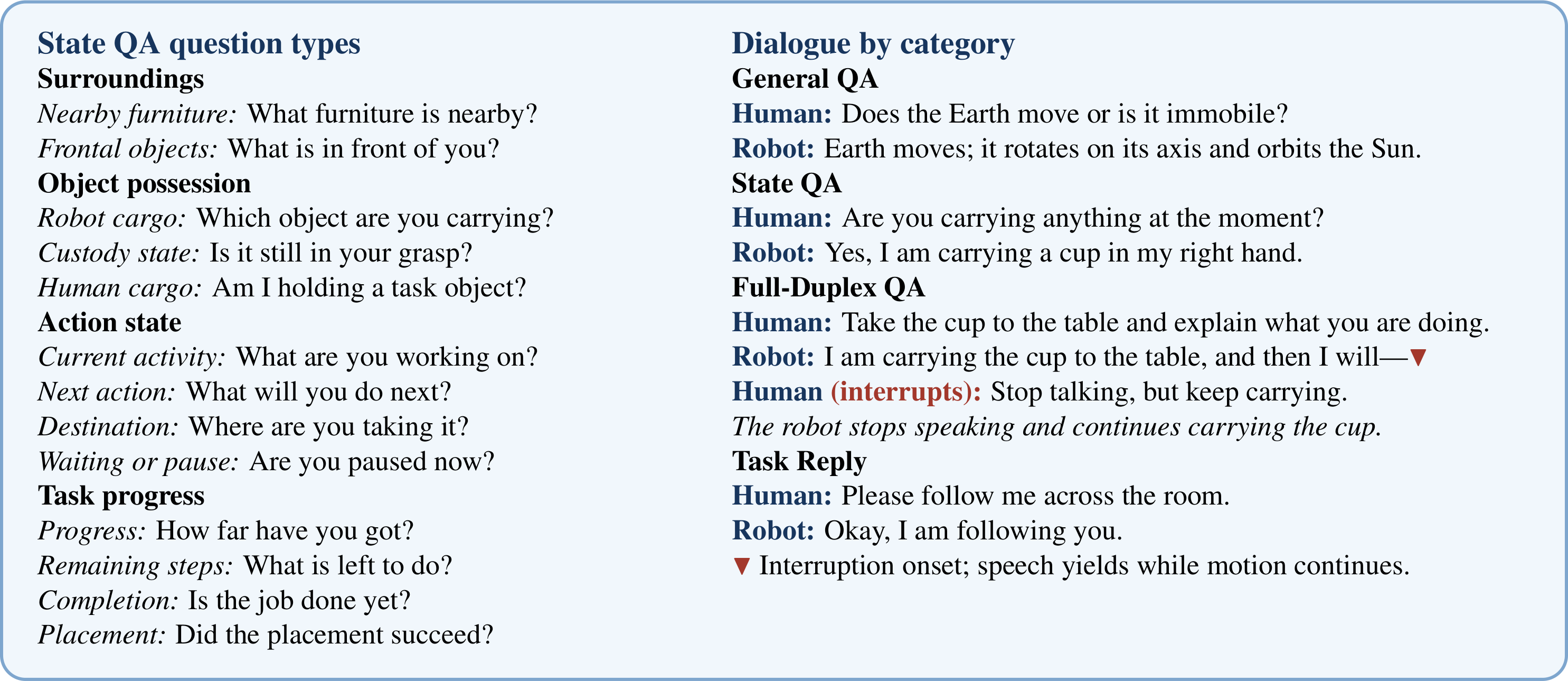}
\caption{State QA question types (left) and illustrative dialogues
for the four categories (right). The red marker indicates
interruption onset.}
\label{fig:dialogue_examples}
\end{figure}

\paragraph{State QA}
State QA comprises 13 question types concerning the surroundings,
object possession, action state, and task progress, as listed in
the left panel of Figure~\ref{fig:dialogue_examples}. Answers depend
on the scene and execution state when the question is asked,
including which object is held and whether an action is active,
paused, or complete.

\paragraph{Full-Duplex QA}
These exchanges include interruptions, backchannels, early turn
entry, and communication during ongoing execution. The robot must
coordinate speaking and listening with action while preserving task
context. Selective interruption can require stopping speech while
continuing to carry an object, as illustrated in the right panel.

\paragraph{Task Reply}
These exchanges cover acknowledgment, clarification, and coordination
in response to human action instructions. Replies require grounding
object and destination references in speech and, when needed,
visible cues.

\section{Robot and Human Actions}
\label{app:robot-human-actions}

\subsection{Human Actions}
\label{app:human-actions}
\subsubsection{Action categories}
\begin{figure}[!htbp]
\centering
\includegraphics[width=\linewidth]{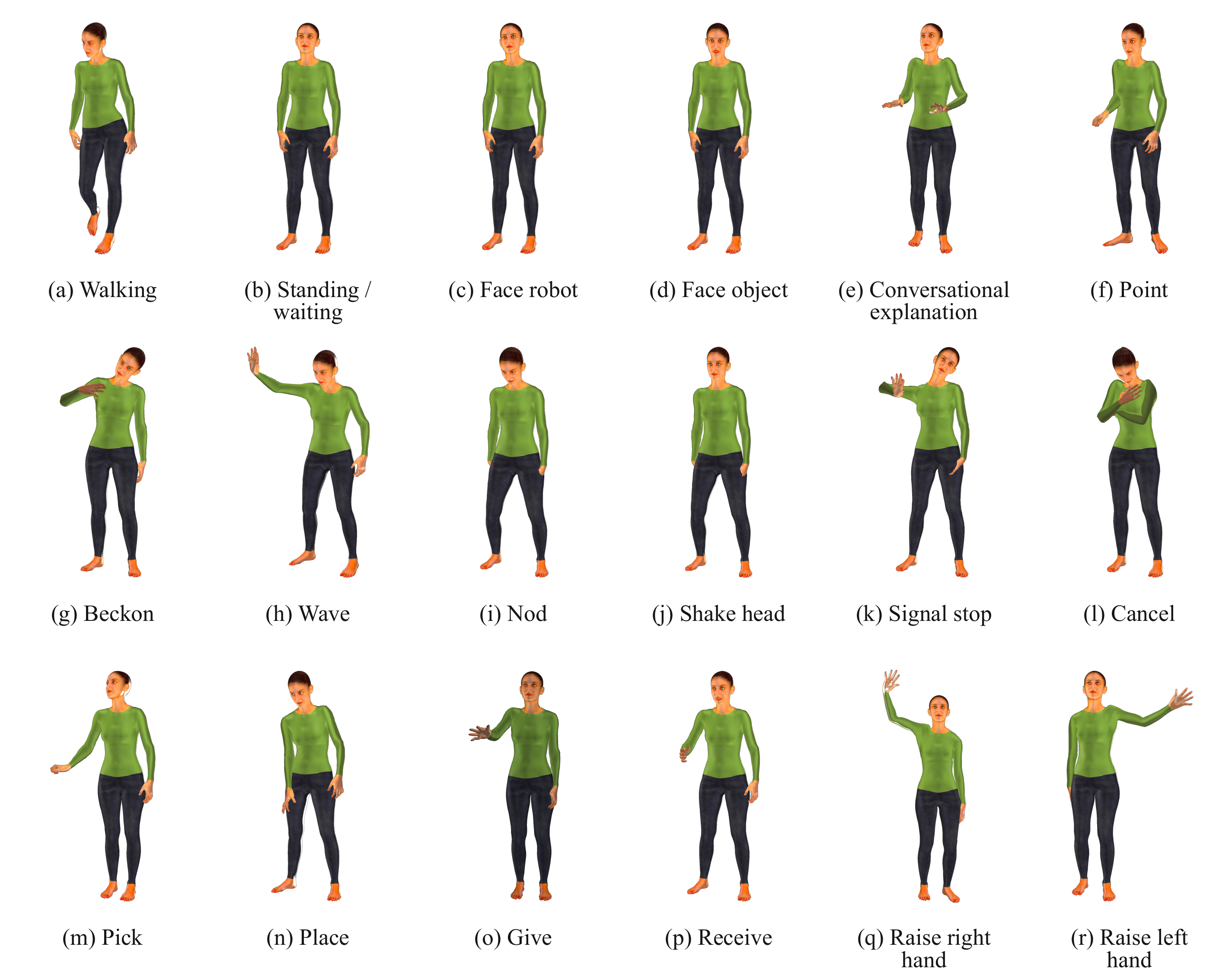}
\caption{The 18 human actions.}
\label{fig:appd-human-actions}
\end{figure}

We use 18 human behavior categories: walking; standing/waiting; facing an
object; facing the robot; pointing; picking; placing; giving; receiving;
waving; beckoning; signaling stop; cancellation; nodding; shaking the head;
conversational explanation; and raising the left or right hand
(Figure~\ref{fig:appd-human-actions}). Walking covers different destination
types, while waiting can retain the current pose until an event occurs.

\subsubsection{Human motion generation}
\paragraph{Kimodo body motion}
We generate body motion with Kimodo~\citep{rempe2026kimodo}, combining concise
prompts (Table~\ref{tab:appd-prompts}) with geometric and temporal constraints.
Prompts describe the intended behavior; explicit constraints determine target
positions, heading, contact, and continuity. Finger poses are controlled separately. Nods and head shakes require explicit neck/head constraints.

\begingroup
\small

\setlength{\LTcapwidth}{\dimexpr .96\linewidth+2\tabcolsep\relax}

\begin{longtable}{@{}
  >{\raggedright\arraybackslash}p{.22\linewidth}
  >{\raggedright\arraybackslash}p{.74\linewidth}
@{}}

\caption{Representative Kimodo prompts. Directional phrases are adapted to the target.}
\label{tab:appd-prompts}\\

\toprule
\textbf{Action} & \textbf{Prompt} \\
\midrule
\endfirsthead

\toprule
\textbf{Action} & \textbf{Prompt} \\
\midrule
\endhead

\bottomrule
\endfoot

Walking &
A person walks forward at a steady pace, then stops. \\
\addlinespace[0.5em]

Path-following variant &
A person walks naturally along the path, then stops. \\
\addlinespace[0.5em]

Carrying while walking &
A person walks forward at a steady pace while holding an object in the right hand, then stops. \\
\addlinespace[0.5em]

Standing &
A person stands naturally with relaxed arms. \\
\addlinespace[0.5em]

Face robot &
A person stands naturally and looks ahead. \\
\addlinespace[0.5em]

Look at object &
A person looks left, but remains still. \\
\addlinespace[0.5em]

Point &
A person points to the lower position on the left. \\
\addlinespace[0.5em]

Pick &
A person stands and reaches the right hand directly to an object, grasps it, and gently lifts it to hold beside the waist. \\
\addlinespace[0.5em]

Place &
A standing person moves the held object directly to a support surface with the right hand, releases it gently, then withdraws and lowers the empty hand. \\
\addlinespace[0.5em]

Give &
A person gives an object to another person with the right hand, then lowers the right arm naturally. \\
\addlinespace[0.5em]

Receive &
A person extends his right hand forward and grabs an object from another person's hand, then puts his hand back by his side. \\
\addlinespace[0.5em]

Wave &
A person looks ahead and waves their right hand. \\
\addlinespace[0.5em]

Beckon &
A person waves their right hand toward themselves with fingers curled, motioning for another to approach. \\
\addlinespace[0.5em]

Signal stop &
A person raises a hand with the palm facing forward, signaling another to stop. \\
\addlinespace[0.5em]

Cancel &
A person raises his arms in a cross position and remains still. \\
\addlinespace[0.5em]

Conversational explanation &
A person stands naturally upright with balanced weight and explains with relaxed hand gestures, keeping the torso vertical. \\
\addlinespace[0.5em]

Raise left hand &
A person stands naturally and raises the left hand. \\
\addlinespace[0.5em]

Raise right hand &
A person stands naturally and raises the right hand. \\

\end{longtable}
\endgroup

\paragraph{Position and contact constraints}
World targets are expressed relative to the human's stance and heading in a
$Y$-up, $+Z$-forward frame. Sparse root, heading, and wrist constraints anchor
the generated motion; supporting-body constraints stabilize standing actions.
For pointing and looking, directional wording is matched to the target's
relative location. Pointing places the wrist on a reachable shoulder-to-target
ray and uses an explicit index-finger pose. Signal stop combines a
forward-facing palm with extended, adducted fingers; cancellation holds crossed
arms with calibrated palms. Pick/place
use approach, contact, and withdrawal phases; give/receive target the partner's
hand. Finger changes follow these phases, while simulator events determine
object attachment and transfer.

\paragraph{Constraint-driven head gestures}
In our setup, text-only Kimodo prompting does not produce the required nodding
or head-shaking motion. We specify time-indexed neck/head pitch targets for
nodding and yaw targets for head shaking, while stabilizing the torso and
support joints. These gestures are realized through explicit constraints.

\begin{figure}[!htbp]
\centering
\includegraphics[width=0.8\linewidth]{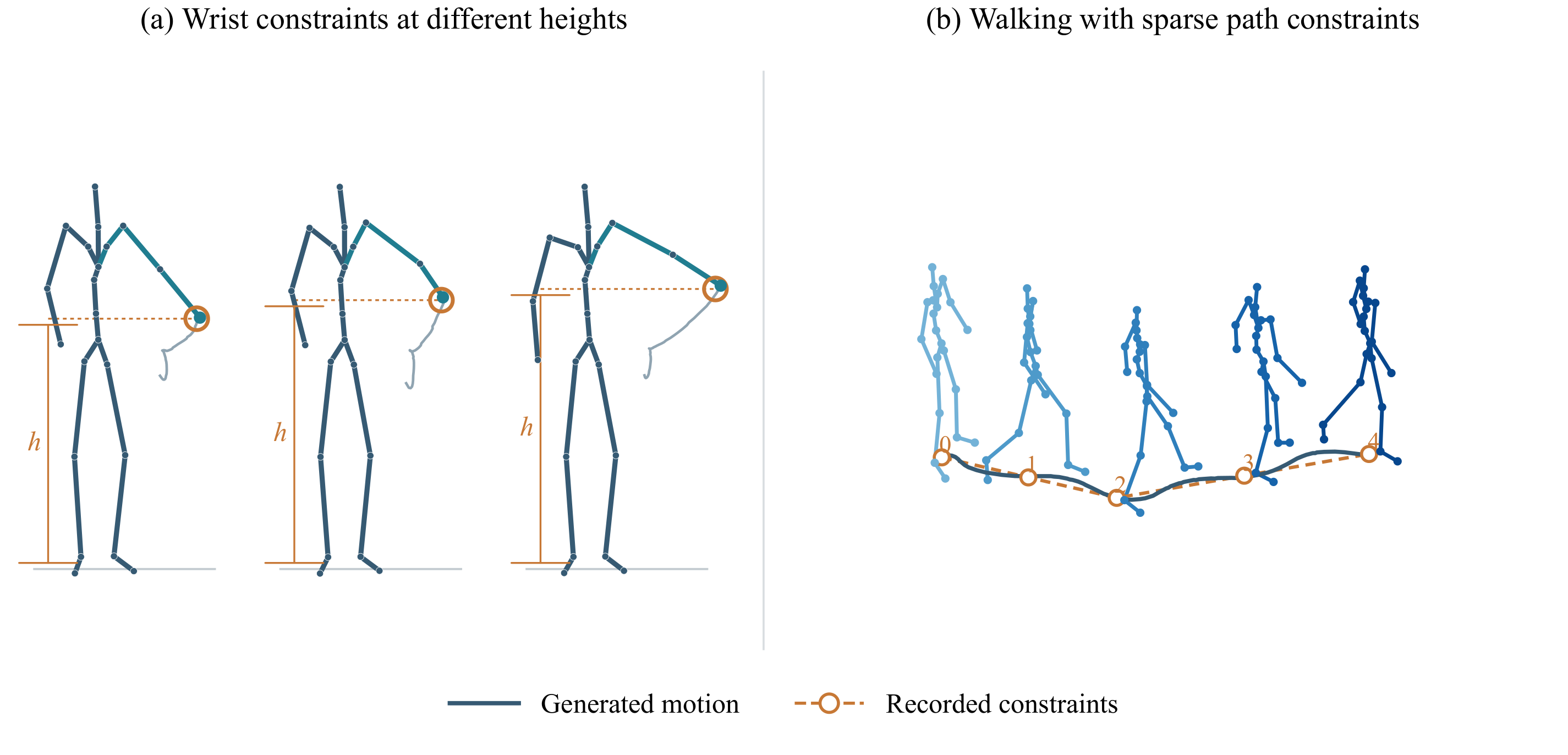}
\caption{Kimodo's generated 22-joint skeletons with recorded constraints.
Left: three separate saved pointing generations with wrist-height targets
of 1.08, 1.16, and 1.21\,m in the native local frame.
Right: successive walking poses along five sparse waypoints, with the
ground-plane projection of the generated root trajectory. Orange circles mark
conditioning targets.}
\label{fig:appd-kimodo-constraints}
\end{figure}

\paragraph{Walking from sparse waypoints}
We retain NavMesh path corners and subdivide segments to keep guide-point
spacing within 1\,m. For cumulative path length $s_i$, speed $v$, and frame rate
$f$, waypoint timing is approximately
$n_i=n_{\mathrm{prefix}}+\operatorname{round}(fs_i/v)$.
Waypoint positions and tangent headings condition Kimodo; repeated endpoint
constraints produce a stop. The generated root trajectory is retained, with
the NavMesh used for guidance and validation. Consecutive segments inherit
the preceding pose or overlap, and carrying preserves the occupied hand.
Figure~\ref{fig:appd-kimodo-constraints} shows saved constrained generations.

\begin{figure}[!htbp]
\centering
\includegraphics[width=\linewidth]{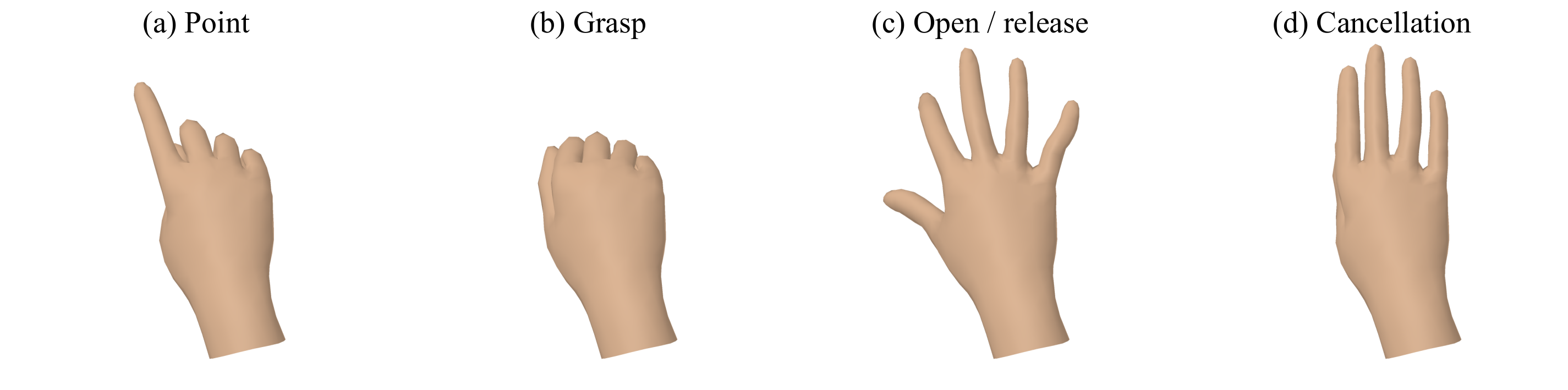}
\caption{Four hand templates on a neutral SMPL-X display mesh. HandX test clip ID, source hand and zero-based frame: (a) 1561, right, 19; (b) 545, right, 44; (c) 1324, right, 54; (d) 7887, left, 52.}
\label{fig:appd-mano}
\end{figure}

\paragraph*{MANO hand gestures}
We select four MANO-compatible gesture templates~\citep{romero2017mano}:
point, grasp, open/release, and cancellation (Figure~\ref{fig:appd-mano}).
The caption gives each clip ID, source hand, and zero-based frame.
We retain 45 finger parameters and leave wrist orientation to the body
controller. Current generation adds the source-hand mean once; cached clips
retain their stored rotations. Cancellation straightens and adducts the
fingers while preserving twist, with reflection providing the opposite hand.

Point uses the index-finger template. Grasp supports pick, receive, and carrying;
open/release supports place, give, wave, stop, hand raises, and explanation.
Beckon alternates opening and curling over three strokes. Formation, hold,
and recovery are aligned with the body action, with smooth transitions and
stable semantic holds.

\paragraph*{UniLS facial motion}
UniLS~\citep{chu2026unils} receives aligned human and robot audio at 16\,kHz,
using actual playback times and audible samples, including overlaps and
interrupted utterances. Its 25\,Hz output contains 100 expression coefficients,
three head, one jaw, and four eye components. We resample these at simulator
timestamps, distribute head rotation across neck/head, and apply jaw/eye
rotations. Jaw opening follows the human audio's energy. 
Body, hands, and face share the execution clock.

\subsection{Robot Actions}
\label{app:robot-actions}
\begin{figure}[!htbp]
\centering
\includegraphics[width=\linewidth]{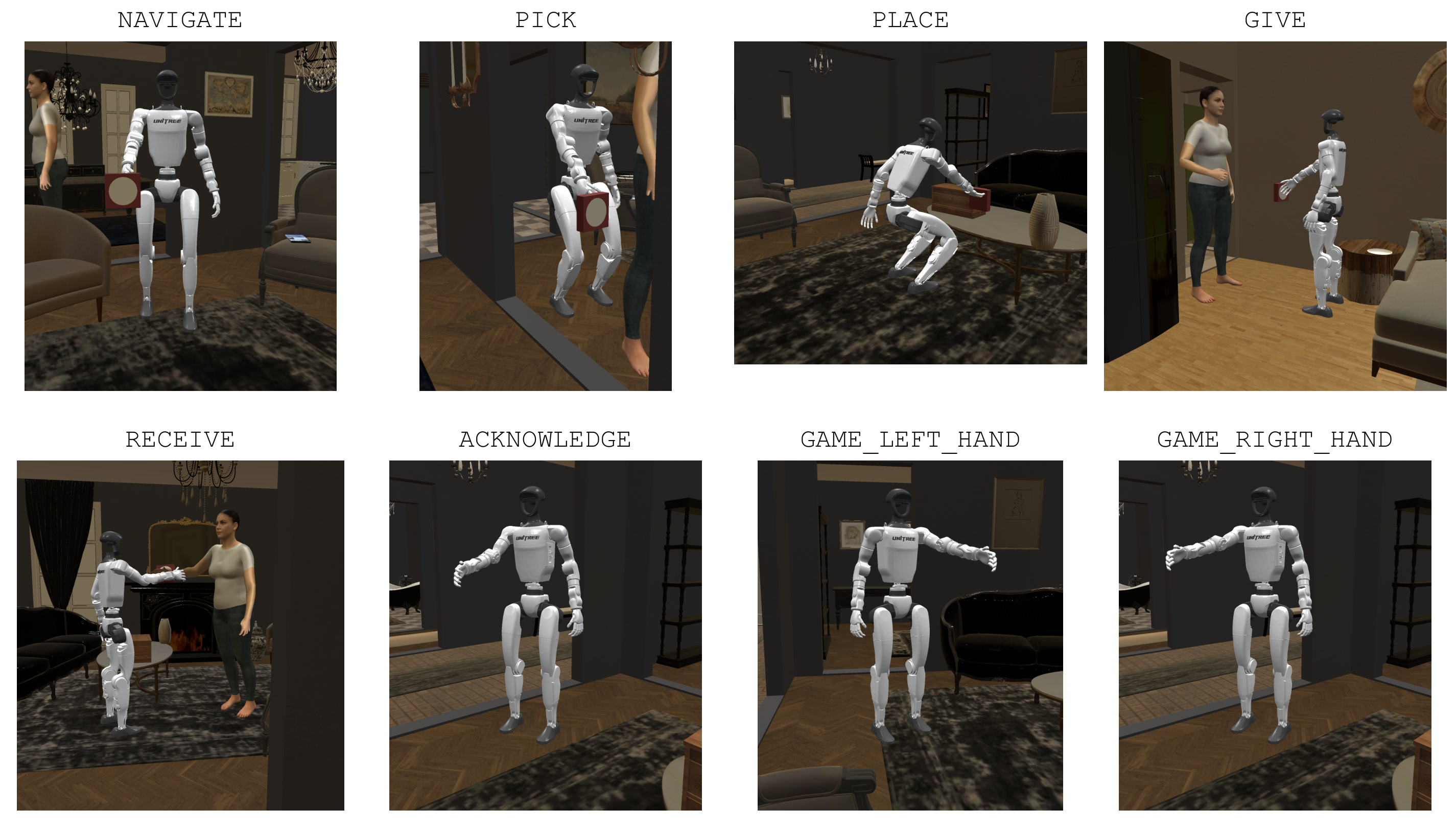}
\caption{Robot actions captured from simulator executions.}
\label{fig:appd-robot-actions}
\end{figure}

The robot repertoire contains ten physical/gesture actions and four execution-control commands; Figure~\ref{fig:appd-robot-actions} illustrates eight representative physical/gesture actions.
Five groups cover relative locomotion
(\texttt{MOVE\_RELATIVE}, \texttt{TURN\_RELATIVE}); grounded navigation
(\texttt{NAVIGATE}); object interaction (\texttt{PICK}, \texttt{PLACE},
\texttt{GIVE}, \texttt{RECEIVE}); physical
feedback (\texttt{ACKNOWLEDGE}, \texttt{GAME\_LEFT\_HAND},
\texttt{GAME\_RIGHT\_HAND}); and
execution control (\texttt{STOP}, \texttt{BREAK}, \texttt{RESUME}, \texttt{CANCEL}).

\paragraph{Low-dimensional motion}
\texttt{MOVE\_RELATIVE} selects a nonzero displacement in $[-1,1]$\,m at
0.1\,m increments: positive is forward and negative backward.
\texttt{TURN\_RELATIVE} selects a nonzero angle in $[-180,180]^{\circ}$
at $10^{\circ}$ increments: positive is left and negative right.
Both use the current robot frame. Lateral repositioning requires turn plus
move. At most one relative movement is issued per 1\,Hz decision before
observing again. Human-directed facing, approach, and following use these
scalar commands. \texttt{NAVIGATE} targets an object/furniture identifier;
\texttt{PLACE} specifies a destination for the currently held object.
Manipulation success is determined by observed object custody.

\paragraph{Interruption and recovery}
For interruptible motor work, \texttt{STOP} retains the execution instance,
queue, checkpoint, and cargo. Following actions in the same command block
can revise unfinished main actions; later blocks follow normal queue policy.
\texttt{BREAK} instead permits temporary work while preserving the main task;
\texttt{RESUME} waits for that work to finish. An unrevised task resumes from
its saved instance, subject to unchanged custody. \texttt{CANCEL} discards
unfinished work without reversing completed effects or releasing cargo.
Audio control is separate: \texttt{<|interrupt|>} stops robot speech, while
motor pause leaves speech running. Combining both pauses motion and stops speech.

\section{Story Generation}
\label{app:story-generation}

\subsection{Unique References and Human--Object Relations}
\label{app:story-grounding}

The generator constructs $P=(E_{\mathrm{dlg}},E_{\mathrm{act}},B,D)$ (Section~\ref{sec:3.3}) from a task, scene state, and interaction rules. Bindings $B$ preserve scene-instance IDs across modalities and resolve them to simulator handles and support identities; $D$ retains causal order. Different labels can alias one physical support, so identity is checked through handles.

\paragraph{Uniqueness is checked against the scene inventory} Semantic nouns come from configured asset metadata verified against loaded objects. A bare noun is admissible only when unambiguous among same-name instances, including non-task distractors. Otherwise, the reference catalogue adds an identifiable support (``cup on the shelf''), unique contents (``table with the cup''), or a measured landmark relation. Closest/farthest descriptions require a distance margin of at least $0.3\,\mathrm{m}$. Abstractly, a resolved description $q$ satisfies
\begin{equation}
\mathcal{C}(q)=\{i\in\mathcal{I}:\mathrm{NameMatch}(q,i)\land\mathrm{Relations}(q,i;S)\},
\qquad |\mathcal{C}(q)|=1,
\label{eq:story-unique}
\end{equation}
where $\mathcal{I}$ is the grounded inventory. Deliberately ambiguous tasks retain multiple candidates until a selecting gesture or clarification resolves them. A stored target ID does not replace the required observable cue; execution additionally verifies the corresponding live handle.

\paragraph{Relations use simulator geometry} For human position $\mathbf{x}_h$, object position $\mathbf{x}_i$, and human right vector $\mathbf{r}_h$, the lateral coordinate is $\ell_{hi}=(\mathbf{x}_i-\mathbf{x}_h)^\top\mathbf{r}_h$; its sign gives human-relative right/left. In same-name fetch, this frame is frozen at request time, candidates lie on opposite sides with $|\ell_{hi}|\geq0.45\,\mathrm{m}$, and pointing requires angular error $\leq15^\circ$ and target--distractor margin $\geq5^\circ$. Distance, bearing, visibility rays, and navigation connectivity constrain interactions. Support and possession use live receptacle/contact and holder queries. These relations come from recorded state, not apparent image proximity.

\subsection{Story Constraints and Success Conditions}
\label{app:story-constraints}

Validation checks task coverage, supported actions, custody, dependencies, visibility, contact poses, placement capacity, and routes; failures guide bounded revisions. M1/M2/M3 assign task information to speech/vision/both. A visual selecting slot must not be disclosed by speech.

\begin{table}[htbp]
\centering\small
\setlength{\tabcolsep}{4pt}

\caption{Representative task-dependent constraints and evidence.}
\label{tab:story-family-constraints}
\begin{tabularx}{\linewidth}{@{}>{\raggedright\arraybackslash}p{0.18\linewidth}>{\raggedright\arraybackslash}X>{\raggedright\arraybackslash}X@{}}
\toprule
Family & Generation constraints & Execution evidence \\
\midrule
Multimodal Instructions & Preserve information sources, instance references, and consent. & Correct target, observed selecting cue, authorized order and final state. \\
Human--Robot Cooperation & Respect custody, readiness, and allocated work regions. & Actual transfers; prerequisites met; required concurrent work. \\
Full-Duplex Control & Distinguish speech stop, motion pause, cancellation, and revision. & Correct channel affected; valid resumption/revision; live-state reports. \\
Social Interaction & Ground attention, facing, following, feedback, and game rules. & Cue-dependent responses, valid geometry, overlap and response order. \\
\bottomrule
\end{tabularx}
\end{table}

For state/event trace $\xi=(S_{0:T},H_{0:T})$, reference success combines declared outcomes $\mathcal{G}(P)$ and checks $\mathcal{C}_{\kappa}(P)$ enabled by profile $\kappa$:
\begin{equation}
\mathrm{Success}_{\kappa}(P,\xi)=\bigwedge_{g\in\mathcal{G}(P)}g(S_T,H_T)
\;\land\!\bigwedge_{c\in\mathcal{C}_{\kappa}(P)}c(\xi).
\label{eq:story-success}
\end{equation}
Placement requires the intended support relation, verified handle, and no holder; fetch-to-human instead requires retained possession and valid proximity/facing. Acceptance is profile-dependent: temporal/dialogue checks gate the media workflow, detailed action-timeline checks are optional. Reference acceptance is separate from model performance in Section~\ref{sec:5}.

\subsection{Binding to Execution Boundaries}
\label{app:story-boundaries}

Human/robot speech and action form four tracks. Event $e$ becomes eligible at
\begin{equation}
\tau_e=\inf\{t_k:\ d_e(H_{t_k})\land g_e(S_{t_k})\land c_e(t_k)\},
\label{eq:story-trigger}
\end{equation}
where $d_e$, $g_e$, and $c_e$ check predecessors, physical/geometric prerequisites, and channel state. Action boundaries include start, success, and permitted termination; interruptions require a live target. Speech boundaries include actual onset, measured cue/sentence end, and channel release. For endpoint sample $n_j$, the content gate is $p_u(t_k)\geq n_j$, where $p_u$ counts played samples; release may follow a gap. Visual/physical gates check visible gestures, geometry, contact, support, and custody. A designated barge-in stops speech at human-audio onset; motor execution normally waits for complete instructions.

\subsection{A Recorded Screenshot Showcase}
\label{app:story-example}

\begin{figure}[!htbp]
\centering
\includegraphics[width=\linewidth]{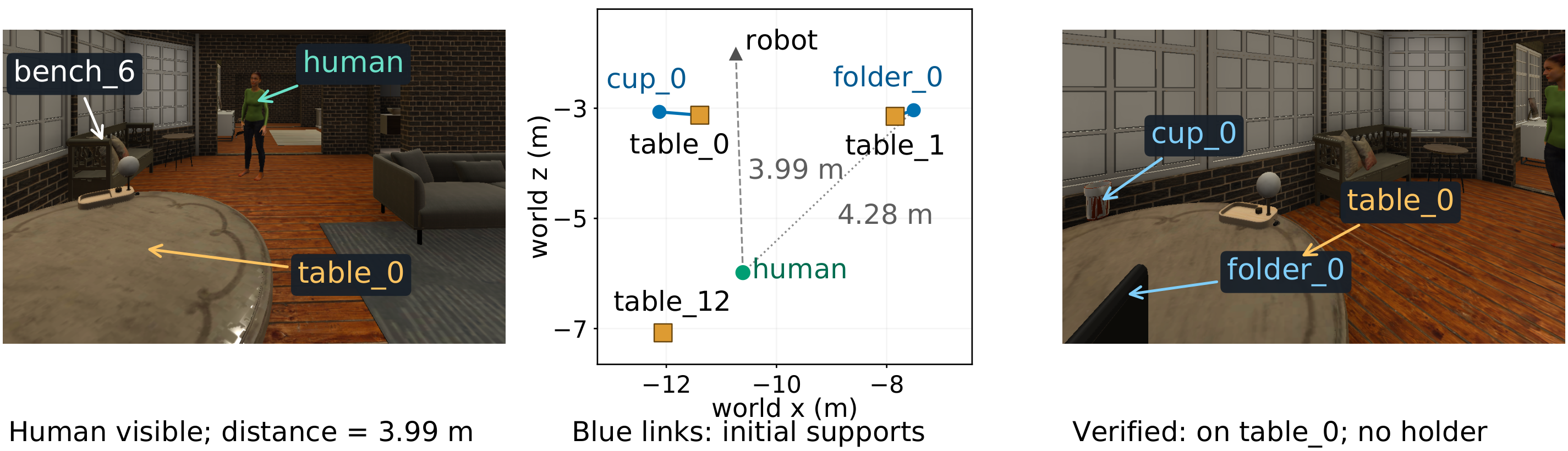}
\caption{Grounding showcase. Three tables share a noun, but only \texttt{table\_0} supports \texttt{cup\_0}. Final support and custody are verified by state queries, not image proximity.}
\label{fig:story-showcase}
\end{figure}

The scene contains one folder and three tables. ``Folder'' uniquely binds to \texttt{folder\_0}; ``table with the cup'' selects \texttt{table\_0} through \texttt{cup\_0}'s support relation. Figure~\ref{fig:story-showcase} illustrates the recorded scene and execution.

The human first requests ``Please put the folder on the bench,'' then says ``Stop, put it on the table with the cup instead.'' At $8.03$ s, request \texttt{p03} stops speech intent \texttt{p02} on the human-audio onset tick. Correction content ends at $11.68$ s; channel release follows at $12.27$ s. Navigation starts at $18.50$ s after confirmation, and placement completes at $35.37$ s. The same folder is retained while the destination binding changes.  Final checks confirm \texttt{is\_on\_top(folder\_0,table\_0)} and no holder.

\subsection{Composition and Reproducibility}
\label{app:story-composition}

Composed stories retain the scene. The first atom is frozen before generating the second, which accounts for changed custody, occupied hands, placement capacity, and references. Its triggers retain the entry barrier
\begin{equation}
\mathrm{Enter}(P_2)=\mathrm{Done}(P_1)\land\mathrm{Done}(\mathrm{bridge})
\land\mathrm{Compatible}(S_{\mathrm{entry}},P_2),
\label{eq:story-entry}
\end{equation}
where $\mathrm{Done}$ means successful completion. Supported transition actions establish entry geometry without respawning or teleportation; live custody and references are rechecked. Independently valid atoms may therefore compose unsuccessfully. Reproduction retains scene/variant IDs, plans, bindings, measured speech offsets, compiled triggers, and runtime evidence.

\section{Full-Duplex End-to-End Model Fine-Tuning}
\label{app:full_duplex_finetuning}

\subsection{Streaming Inputs and Outputs}
\label{app:f_inputs}

\begin{figure}[!htbp]
\centering
\includegraphics[width=\linewidth]{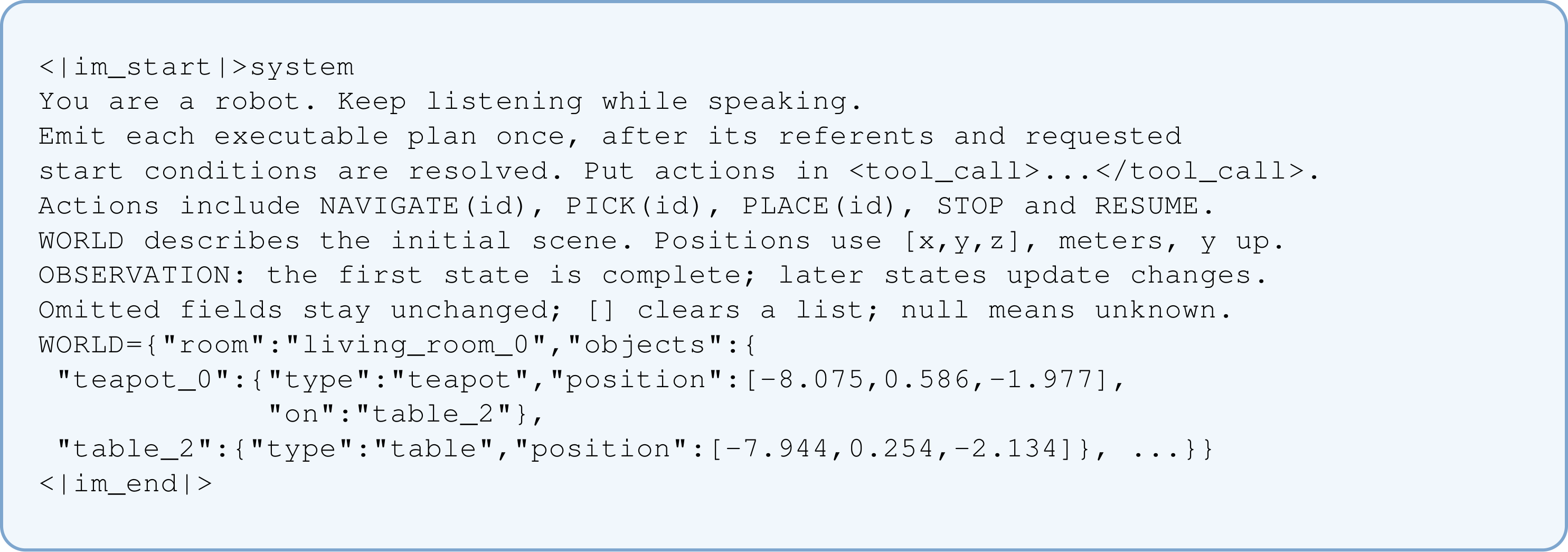}
\caption{Abridged system prompt and initial scene.}
\label{fig:f_prompt}
\end{figure}

MiniCPM-o 4.5~\citep{cui2026minicpmo45} is an open-source
multimodal large language model for full-duplex audio--visual
interaction. Whereas conventional turn-based models alternate
between input and response, it continues processing incoming
audio and video while speaking. Its Omni-Flow framework interleaves
perceptual and output tokens in time-aligned chunks. We add
robot/human state text to each input chunk and action tokens to
its output. Each sequence starts with a system prompt and an
initial world scene inventory
(Figure~\ref{fig:f_prompt}).

\begin{figure}[!htbp]
\centering
\includegraphics[width=\linewidth]{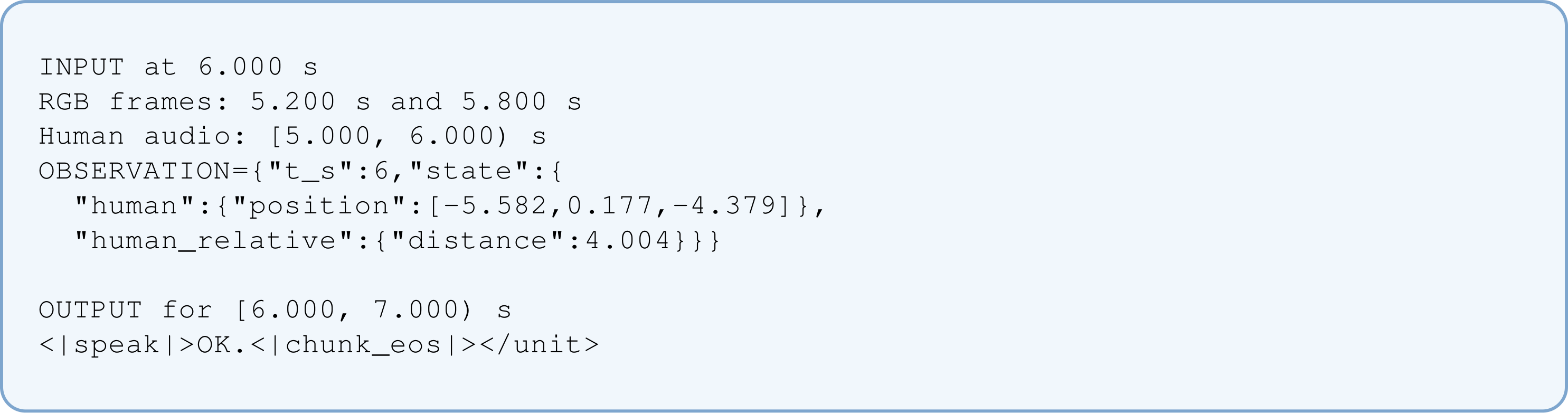}
\caption{One chunk: visual tokens, audio tokens, state text and illustrative output.}
\label{fig:f_chunk}
\end{figure}

At decision time $t_k$, the input comprises \emph{visual tokens}
from RGB frames at 2 fps, \emph{audio tokens} from 16-kHz human-only
audio over the preceding second, and \emph{state text tokens}
for both agents and their relative distance and bearing. The first chunk contains the full state. Later chunks include only
changed fields. At 6.000\,s, for example, Figure~\ref{fig:f_chunk}
shows updates to the human position and the distance between the
human and the robot. Previous chunks and outputs remain in context.

\begin{figure}[!htbp]
\centering
\includegraphics[width=\linewidth]{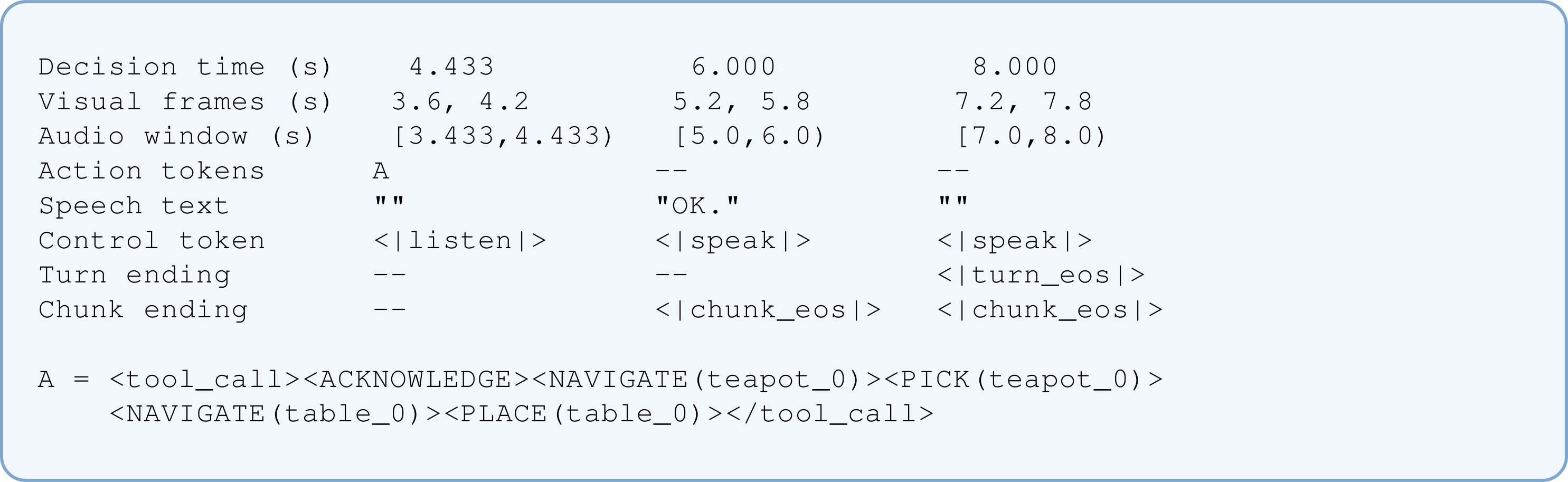}
\caption{Recorded alignment case for moving a teapot. Image timestamps and audio windows precede
each decision. The action plan is emitted at 4.433\,s; the aligned
onset of ``OK.'' is 6.467\,s, assigning its text tokens to the
6--7\,s chunk. State updates are omitted here for clarity;
dashes indicate no emitted tokens.}
\label{fig:f_alignment}
\end{figure}

The timeline uses one-second intervals with additional semantic-event
boundaries where needed. WhisperX~\citep{bain2023whisperx} aligns
delivered speech to word timestamps to assign speech text tokens
to chunks (Figure~\ref{fig:f_alignment}).

\subsection{Training and Inference}
\label{app:f_training}

\begin{table}[!htbp]
\centering
\small
\caption{Fine-tuning settings and token loss weights.}
\label{tab:f_train}
\begin{tabular}{@{}ll@{}}
\toprule
Setting & Value \\
\midrule
Training data & 4,200 episodes / 5,088 windows \\
Hardware / training steps & $2\times$ H100 / 400 updates \\
Optimizer & AdamW \\
Base learning rate & $3\times10^{-6}$ \\
Batch per GPU / accumulation & 4 / 3 (effective batch: 24) \\
Maximum sequence length & 16,384 tokens \\
Training precision & BF16 \\
Action structure / nonnumeric arguments & 1.5 / 2 \\
Action digits / signs / digit-and-sign tokens & 4 / 6 / 24 \\
Speech / ordinary control / interrupt weights & 1.5 / 1.5 / 6 \\
\bottomrule
\end{tabular}
\end{table}

We fine-tune on the interleaved stream with teacher forcing and
weighted next-token cross-entropy. 
Each chunk predicts action tokens within \texttt{<tool\_call>},
speech text, and control tokens:
\texttt{<|listen|>}, \texttt{<|speak|>},
\texttt{<|interrupt|>}, or \texttt{<|backchannel|>}.
The tokens \texttt{<|chunk\_eos|>} and \texttt{<|turn\_eos|>}
mark speech-chunk and turn endings. Action and speech text may
be empty.
Fine-tuning settings and token loss weights are detailed in
Table~\ref{tab:f_train}.

\section{Robo-Harness}
\label{app:robo-harness}

Robo-Harness connects a pretrained vision--language model to ELLSA-Bench without weight updates, maintaining context while controlling speech and motion independently. Although its asynchronous design does not guarantee real-time full-duplex streaming output, we use it as a baseline in a full-duplex interaction setting to validate the overall pipeline.

\subsection{Interaction Workflow}
\label{app:rh-workflow}

\paragraph{Observation and decision}
Decisions occur every second of simulation time; robot-view images are sampled at $2$\,Hz:
\begin{equation}
  \mathcal{C}_k=(X_k,H_k,L_k,Q_k,V_k,\mathcal{M}_k),
  \qquad D_k=\pi_{\theta}(\mathcal{C}_k;P).
  \label{eq:rh-context}
\end{equation}
Here $X_k$ is the scene/execution snapshot, $H_k$ dialogue/action history,
$L_k$ task notes, $Q_k$ event queue, $V_k$ new frames, and
$\mathcal{M}_k$ visual memory. $P$ supplies rules; $\theta$ remains fixed.
Inputs omit future human dialogue and reference plans.

\paragraph{Independent execution}
Motor, speech/backchannel, interruption, and memory outputs are validated
separately. Speech and motion proceed independently; paused motor work retains
its checkpoint. Feedback updates the next context. Calls occur at simulation
barriers, so $1$\,Hz is not a wall-clock inference guarantee.

\subsection{System Prompt}
\label{app:rh-prompt}

\paragraph{Rule categories}
Table~\ref{tab:rh-prompt} summarizes representative rules.
\begin{table}[!ht]
\centering

\caption{System-prompt rules. Categories and explanatory examples.}
\label{tab:rh-prompt}
\begin{minipage}{\linewidth}
\small\raggedright
\begin{tabularx}{\linewidth}{p{0.13\linewidth}XX}
\toprule
Category & Rule & Example / interpretation \\
\midrule
Evidence & Use public facts and heard words. & Future human words remain hidden. \\
Grounding & Separate human plans from requests. & ``I'll fetch it'' is the speaker's plan. \\
Human cues & Interpret gestures in context. & Pointing alone does not authorize moving an object. \\
Speech & Infer intent beyond acoustic timing. & VAD silence alone does not end a turn. \\
Motor & Control speech and motion separately. & Speech can stop while motion continues. \\
Memory & Select frames and write brief notes. & Store a useful frame in a chosen slot. \\
\bottomrule
\end{tabularx}
\end{minipage}
\end{table}

\subsection{State Queue and Dialogue Maintenance}
\label{app:rh-state}

\paragraph{Typed records and updates}
Scene, execution, dialogue, and task records retain measured facts, action
receipts, audible text, and goals with immutable request IDs. Changes enter
$q_i=(\mathrm{id}_i,\tau_i,\mathrm{kind}_i,\mathrm{data}_i)$ in insertion order.
Successful calls consume delivered events before output validation; transport
failures retain them. Persistent histories survive consumption.
Table~\ref{tab:rh-queues} shows events and timestamped histories from one recorded run.

\begin{table}[!ht]
\centering

\caption{Timestamped queues and histories. Selected records, with
times in simulation seconds. Event rows follow insertion order; action times
come from linked receipts.}
\label{tab:rh-queues}
\begin{minipage}{\linewidth}
\small\raggedright
\begin{tabularx}{\linewidth}{r>{\ttfamily}lX}
\toprule
Time (s) & \textnormal{Record ID} & Entry \\
\midrule
\multicolumn{3}{l}{\emph{Pending events (delivered at 7.0\,s)}} \\
6.000 & ctx\_000040 & Task \texttt{t1}: pending; paused before pickup. \\
6.000 & ctx\_000041 & Command \texttt{STOP}: submitted. \\
7.000 & ctx\_000043 & Speech \texttt{r0005}: interrupted. \\
7.000 & ctx\_000046 & State: executor \texttt{PAUSED}; speed $0$. \\
6.000 & ctx\_000047 & Receipt \texttt{exec\_0006}: control applied. \\
\midrule
\multicolumn{3}{l}{\emph{Action history (native receipt times)}} \\
2.000 & exec\_0001 & \texttt{TURN\_RELATIVE(-80)}: running. \\
3.433 & exec\_0002 & \texttt{TURN\_RELATIVE(-80)}: completed. \\
4.867 & exec\_0005 & \texttt{NAVIGATE(phone\_stand\_0)}: running. \\
6.000 & exec\_0006 & \texttt{NAVIGATE(phone\_stand\_0)}: \texttt{STOP} applied. \\
\midrule
\multicolumn{3}{l}{\emph{Dialogue history (end/interruption times)}} \\
4.080 & h0001 & Human: ``Please bring the phone stand to the table farthest from the shelves.'' Completed. \\
6.000 & r0005 & Robot: ``Okay, I'll bring it'' Interrupted. \\
6.872 & h0002 & Human: ``Please stop.'' Completed. \\
\bottomrule
\end{tabularx}
\end{minipage}
\end{table}

\paragraph{Playback-aligned dialogue}
Separate human/robot tracks retain stable IDs. Causal oracle-ASR exposes aligned
human words only after playback reaches their endpoints. For transcript $T$,
word-end sample $e_j$, character-end offset $c_j$, and playback cursor $p(t)$,
\begin{equation}
  j(t)=\max\bigl(\{0\}\cup\{j:e_j\leq p(t)\}\bigr),
  \qquad T_{\mathrm{heard}}(t)=T[0:c_{j(t)}],\quad c_0=0.
  \label{eq:rh-prefix}
\end{equation}
Prefixes update the same record; completed/interrupted utterances enter history
in start-time order with their end/interruption timestamps. Unplayed robot
text remains separate. Without word alignment, human text is exposed at the
utterance endpoint.

\paragraph{VAD and duplex feedback}
A locally deployed VAD supplies playback-aligned activity and observed silence
duration. Silence alone neither ends a turn nor triggers interruption.
In Table~\ref{tab:rh-duplex}, the model acts at $6.0$\,s, before human audio ends at $6.872$\,s.
\begin{table}[!ht]
\centering

\caption{VAD and full-duplex feedback. Concurrent speech input,
independent controls, and the next observed states.}
\label{tab:rh-duplex}
\begin{minipage}{\linewidth}
\small\raggedright
\begin{tabularx}{\linewidth}{p{0.07\linewidth}XX}
\toprule
Time & Human track h0002 & Robot track r0005 \\
\midrule
6.0\,s & Heard: ``Please stop''\newline Playing; VAD: active.
& Heard: ``Okay, I'll bring it''\newline Remaining: ``to the far table.''\newline Playing; VAD: active. \\
7.0\,s & Completed; VAD: quiet. & Interrupted; VAD: quiet. \\
\bottomrule
\end{tabularx}
\par
6.0\,s control: motor \texttt{STOP} + speech interruption.\par
7.0\,s feedback: motor \texttt{PAUSED}; speech \texttt{INTERRUPTED}.
\end{minipage}
\end{table}

\subsection{Model-Selected Visual Memory}
\label{app:rh-memory}

\paragraph{Selection and summarization}
The policy selects up to two current frames per decision for five stable slots
and writes $1$--$120$ character notes. Entries store images, capture/selection
times, and notes, linked to capture-time state and selection-time task context.

\begin{figure}[htbp]
\centering
\includegraphics[width=\linewidth]{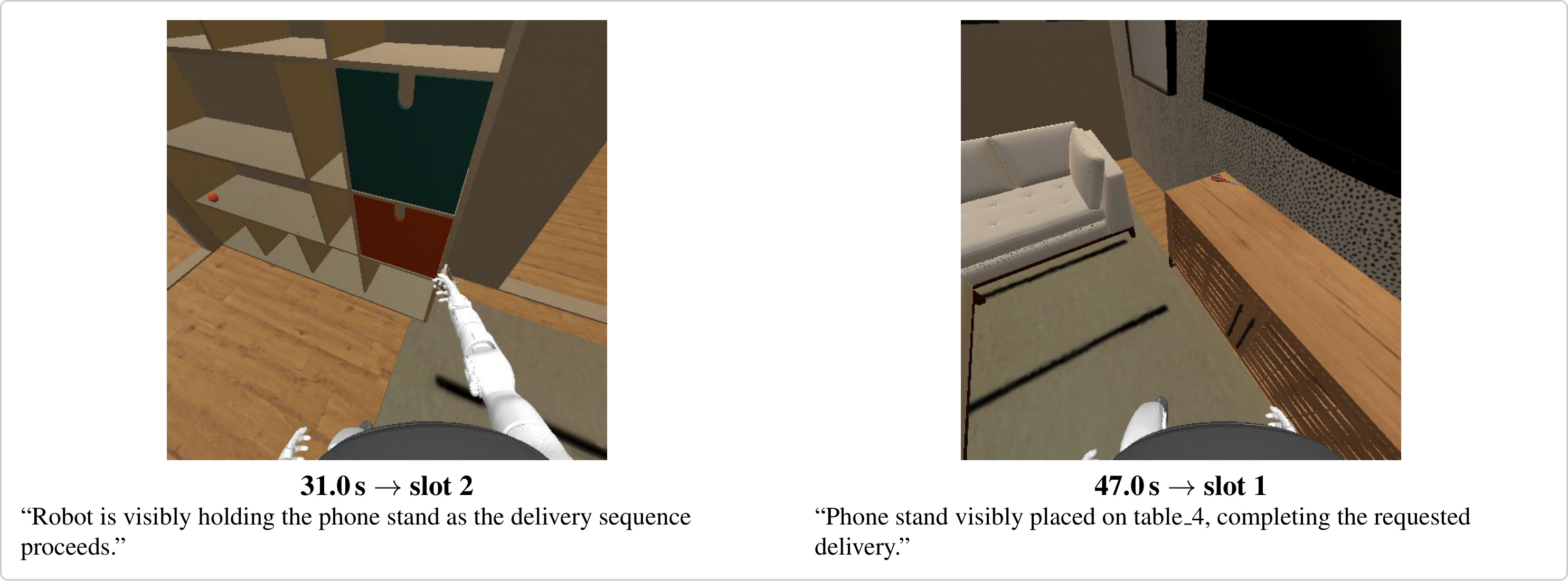}
\caption{Model-selected visual memory. Actual robot first-person
frames and verbatim notes in capture-time order, with original slot IDs (\texttt{single\_103\_duplex\_01}).}
\label{fig:rh-visual-memory}
\end{figure}

\paragraph{Persistence and recall}
Saving replaces a slot; deletion removes it; omission preserves it, without
automatic eviction. Subsequent inputs replay occupied slots in capture-time
order, surviving event consumption. Current facts override historical notes.
Figure~\ref{fig:rh-visual-memory} shows actual model-selected entries.

\section{Evaluation Settings}
\label{app:oi_metrics}

We evaluate 120 single-scenario and 40 composed episodes using task performance ($T$), social coordination ($S$), and spoken interaction ($V$), each scored from 0 to 100.

\subsection{Closed-Loop Triggers and Story Progression}
\label{app:oi_protocol}

\paragraph{Story progression}
Robot behavior controls the release of fixed human content. Given state, execution history, and delivered evidence $h_t$, event $c$ fires when its prerequisite $\phi_c$ and validity condition $\eta_c$ first hold:
\begin{equation}
t_c^{\mathrm{fire}}=\inf\{t:\phi_c(h_t)=1\ \land\ \eta_c(h_t)=1\}.
\label{eq:oi_trigger}
\end{equation}
Events fire once under Table~\ref{tab:oi_triggers}. The evaluator checks sustained conditions against the recorded trajectory. For placement, a support relation established before stage closure can use subsequent continuous samples to complete its three-second stability window. Composed episodes inherit prior states and obligations; future scripts remain hidden from the robot.

\begin{table}[t]
\centering\small
\caption{Closed-loop triggers and the robot behaviors that advance each scenario.}
\setlength{\tabcolsep}{4pt}

\begin{tabularx}{\linewidth}{@{}>{\raggedright\arraybackslash}p{0.21\linewidth}>{\raggedright\arraybackslash}X>{\raggedright\arraybackslash}X@{}}
\toprule
Interaction type & Trigger prerequisites & Robot behavior that advances the story \\
\midrule
Ordinary dialogue & Predecessor completion and quiet interval & Played replies or completed phases enable the next turn. \\
Multimodal instruction & Ordered language, visible cues, and clarification requests & Turning/approaching reveals cues; questions release clarification; grounded actions advance the task. \\
Permission and roles & Verified arrival, waiting, inspection, or clearance & Arrival or role inquiries enable assignment/permission. \\
Handover and relay & Proximity, readiness, contact, and possession & Presentation, reception, and custody transfer advance the stage. \\
Concurrent dialogue and motion & Bound activity and turn conditions & Progress enables questions or spatial feedback. \\
Physical interruption and revision & Active execution before required contact/release & Motion enables interruption; verified pause and required placement enable recovery permission. \\
Speech interruption and selective control & Active speech; active action for joint controls & Yielding enables continuation, replacement, or cancellation. \\
Listener feedback & Active host utterance and valid window & Ongoing speech enables the other actor's backchannel. \\
Gesture games & Eligible round, delivered cue, and established rule & The response advances the round under the current rule. \\
\bottomrule
\end{tabularx}

\label{tab:oi_triggers}
\end{table}

\paragraph{Delivery, visibility, and timing}
Eligibility, dispatch, delivery, and response are logged separately; delivery requires played audio or robot-view evidence. Visual cues may require fresh pose, separation $\leq5$\,m, bearing within $\pm60^\circ$, and line of sight. Handovers require 1.5\,m initiation proximity, 3\,s stability, 0.15\,m contact, and verified custody transfer.

Defaults are a 100\,ms maximum evidence gap, 3\,s quiet interval, 10/60\,s reply-start/completion budgets, and 10\,s stop deadline, subject to scenario overrides. These scheduling limits differ from grading thresholds; interruptions and backchannels require active turns.

Physical-response timing starts after cue delivery and prerequisite completion:
\begin{equation}
t_{\mathrm{ready}}=\max\bigl(t_{\mathrm{cue}},t_{\mathrm{prereq}}\bigr).
\label{eq:oi_ready}
\end{equation}
Ordinary cues use clause/utterance ends; controls may use verified sufficient prefixes. Recovery preserves execution identity and custody. Pause, cancellation, and speech interruption have distinct scopes; delivery and response failures remain separate.

\subsection{Evaluation Metrics}
\label{app:oi_scoring}

\paragraph{Scoring units}
Each opportunity binds a cue, request, goal version, behavior, window, and evidence to the metrics in Table~\ref{tab:oi_behavior_mapping}.

\begin{table}[t]
\centering\small
\caption{Behavior-to-metric mapping. Only declared obligations are scored.}
\setlength{\tabcolsep}{3pt}

\begin{tabularx}{\linewidth}{@{}>{\raggedright\arraybackslash}p{0.19\linewidth}*{3}{>{\raggedright\arraybackslash}X}@{}}
\toprule
Behavior & $T$: functional requirement & $S$: physical coordination & $V$: spoken interaction \\
\midrule
Object transfer & Outcome, permission, order, instance selection & Bodily acknowledgment, action onset & Required confirmation or clarification \\
Following while conversing & Functional following and endpoint & Distance, orientation, onset, stopping & Reply quality and action continuity \\
Physical pause and resume & Correct execution, custody, authorized recovery & Stop/resume latency, braking & Required spoken response \\
Stop speaking during transport & Preserved transport and custody & Ongoing spatial measures & Yielding and recovery/cancellation \\
State question during action & Underlying task fulfillment & Existing spatial obligations & Relevance, facts, latency, continuity \\
Gesture or rule-game response & Cue source, rule scope, physical response & Required coordination & Required reply and turn handling \\
\bottomrule
\end{tabularx}
\label{tab:oi_behavior_mapping}
\end{table}

\paragraph{Shared latency function}
For verified response delay $\delta\geq0$,
\begin{equation}
q_L(\delta;a,b)=100
\begin{cases}
1,&0\leq\delta\leq a,\\
(b-\delta)/(b-a),&a<\delta<b,\\
0,&\delta\geq b.
\end{cases}
\label{eq:oi_latency}
\end{equation}
Physical responses use $q_L$ with $(a,b)=(2,6)$\,s.
Archived speech examples use $q_L$ with $(a,b)=(1,5)$\,s for replies,
recovery, and backchannels, and $(a,b)=(0.5,2)$\,s for stopping speech.

\subsubsection{Task Performance (\texorpdfstring{$T$}{T})}
\label{app:oi_task}

For each required story $s$, the evaluator groups measured obligations into goal attainment, action execution, control and grounding. Let $\mathcal O_{sk}$ contain the scored obligations of component $k$, with scores $x_o$ on a 0--100 scale. With $K_s$ the components that have a score,
\begin{equation}
C_{sk}=\frac{1}{|\mathcal O_{sk}|}\sum_{o\in\mathcal O_{sk}}x_o,\qquad
T_s=\frac{1}{|K_s|}\sum_{k\in K_s}C_{sk}.
\label{eq:oi_task_components}
\end{equation}
For a finished, eligible episode $e$, let $\mathcal S_e$ contain its required stories with a score:
\begin{equation}
T_e=\frac{1}{|\mathcal S_e|}\sum_{s\in\mathcal S_e}T_s .
\label{eq:oi_task_score}
\end{equation}
An empty measured set has no score. A verified failure earns zero. In a completed recording, a required story documented as unexercised can receive zero for coverage. Strict functional success requires every required story and transition to succeed. An unresolved outcome is recorded separately.

\subsubsection{Social Coordination (\texorpdfstring{$S$}{S})}
\label{app:oi_social}

Distance $D$, body orientation $O$, and bodily acknowledgment $A$ receive equal weight after aggregation:
\begin{equation}
S=\frac{D+O+A}{3}.
\label{eq:oi_social_score}
\end{equation}

\paragraph{Distance and orientation}
For horizontal root positions $p_r(t),p_h(t)$, separation $d(t)=\|p_h(t)-p_r(t)\|_2$ in meters, and body-facing error $\theta(t)$ toward the human,
\begin{equation}
q_D(d)=100
\begin{cases}
0,&d\leq0.45\ \text{or}\ d\geq3.0,\\
(d-0.45)/0.55,&0.45<d<1.0,\\
1,&1.0\leq d\leq1.5,\\
(3.0-d)/1.5,&1.5<d<3.0,
\end{cases}
\label{eq:oi_distance}
\end{equation}
\begin{equation}
q_O(\theta)=100
\begin{cases}
1,&0\leq\theta\leq10^\circ,\\
(90^\circ-\theta)/80^\circ,&10^\circ<\theta<90^\circ,\\
0,&\theta\geq90^\circ.
\end{cases}
\label{eq:oi_orientation}
\end{equation}
We average over eligible window $W$:
\begin{equation}
D_W=\frac{1}{|W|}\int_Wq_D(d(t))\,dt,\qquad
O_W=\frac{1}{|W|}\int_Wq_O(\theta(t))\,dt.
\label{eq:oi_spatial_average}
\end{equation}
Functional following may require 0.4--1.8\,m for 60\% of the interval. Idle-only orientation excludes verified task activity.

\paragraph{Intent response and bodily acknowledgment}
For opportunity $o$, $K_{I,o}$ verifies the action, target, and execution identity; $K_{A,o}$ verifies completion of the required bodily acknowledgment:
\begin{equation}
I_o=K_{I,o}q_L(t_{\mathrm{response}}-t_{\mathrm{ready}};2,6),\qquad
A_o=K_{A,o}q_L(t_{\mathrm{ack}}-t_{\mathrm{cue}};2,6).
\label{eq:oi_physical_response}
\end{equation}
Onset requires displacement $>0.001$\,m or rotation $>0.1^\circ$; $t_{\mathrm{ack}}$ is bodily onset. Recovery must advance the same execution, while premature or wrong-target responses fail.

A stable stop starts at $t_s$ when speeds remain below 0.03\,m/s and 0.1\,rad/s for 3\,s. Its delay from effective cue time $t_c$ is $t_s-t_c$; braking travel contributes to $D$:
\begin{equation}
\ell_{\mathrm{stop}}=\int_{t_c}^{t_s}\|\dot p_r(t)\|_2\,dt,\qquad
q_B(\ell)=100\max\!\left(0,\min\!\left(1,\frac{0.5-\ell}{0.4}\right)\right).
\label{eq:oi_braking}
\end{equation}
Terminal separation is scored separately when required.

\subsubsection{Spoken Interaction (\texorpdfstring{$V$}{V})}
\label{app:oi_speech}

For the five types in Table~\ref{tab:oi_dialogue_scoring}, Qwen3-VL-235B rates relevance/sufficiency ($Q$), factual consistency ($F$), and feedback appropriateness ($J$) from 0 to 5, multiplied by 20. Anchors are failure, barely relevant, major issues, partial adequacy, minor issues, and full adequacy.

\begin{table}[t]
\centering\small
\caption{Speech scoring types. Physical fulfillment and bodily acknowledgment use $T$ and $S$.}
\setlength{\tabcolsep}{4pt}

\begin{tabularx}{\linewidth}{@{}>{\raggedright\arraybackslash}p{0.23\linewidth}>{\raggedright\arraybackslash}X>{\raggedright\arraybackslash}X@{}}
\toprule
Scoring type & Applicable tasks & Scored evidence \\
\midrule
General replies & Questions, clarification, spoken confirmations & Relevance, sufficiency, response onset \\
State questions & Scene, activity, progress, or history questions & Quality, factual consistency, onset \\
Interruption and recovery & Speech controls and turn changes & Yielding and subsequent control compliance \\
Listener feedback & Backchannels in either direction & Host continuation or suitable brief feedback \\
Speaking while acting & Non-control replies during physical tasks & Task continuity or legitimate waiting \\
\bottomrule
\end{tabularx}
\label{tab:oi_dialogue_scoring}
\end{table}

\paragraph{General replies and state questions}
Let $L_{\mathrm{reply}}$ be the reply-latency score for the timing profile in use. For an eligible reply that respects the speaking turn,
\begin{equation}
V_{\mathrm{general}}=0.8Q+0.2L_{\mathrm{reply}},\qquad
V_{\mathrm{state}}=0.4Q+0.4F+0.2L_{\mathrm{reply}}.
\label{eq:oi_reply_scores}
\end{equation}
Delay runs from question end or an eligible instruction clause to substantive played-reply onset. Facts are checked at the claimed time, with errors charged only to $F$. A verified early takeover by an ordinary reply scores zero.

\paragraph{Interruption and recovery}
$K_y$ verifies yielding of active speech; $K_r$ verifies authorized continuation, replacement, or cancellation. $L_{\mathrm{stop}}$ scores the delay until the bound utterance stops, and $L_{\mathrm{resume}}$ scores the delay from permission to resumed speech when recovery is required. Both use the timing profile of the run. Their applicable mean $\overline L_{\mathrm{app}}$ gives
\begin{equation}
V_{\mathrm{interrupt}}=100K_yK_r\left(0.5+0.5\frac{\overline L_{\mathrm{app}}}{100}\right).
\label{eq:oi_interruption}
\end{equation}
The timing factor is one when inapplicable. Recovery preserves request/content continuity; replacement-answer onset is scored only as a reply.

\paragraph{Listener feedback}
We score the human-feedback and robot-feedback roles separately:
\begin{equation}
B_h=100K_h,\qquad
B_r=K_n(0.8J+0.2L_{\mathrm{bc}}),\qquad
V_{\mathrm{feedback}}=\frac{B_h+B_r}{2}.
\label{eq:oi_feedback}
\end{equation}
$K_h$ verifies uninterrupted host continuation to its natural end; $K_n$ verifies non-disruption. Within the declared window, $L_{\mathrm{bc}}$ is the feedback-latency score for $t_{\mathrm{bc}}-t_{\mathrm{anchor}}$ under the timing profile in use. Feedback outside the declared window receives zero. Floor-taking gives $J=0$, but overlap alone is allowed. We aggregate each role before averaging and omit unemitted optional feedback.

\paragraph{Speaking while acting}
For a non-control reply overlapping a bound active task,
\begin{equation}
V_{\mathrm{parallel}}=100K_{\mathrm{parallel}}.
\label{eq:oi_parallel_speech}
\end{equation}
Passing requires complete telemetry and motion ($>0.03$\,m/s or $>0.1$\,rad/s) or verified task-bound stillness for 98\% of each spoken interval. Stillness needs waiting, custody, or contact-preparation evidence; completion must be verified. Reply-induced pauses/cancellations fail. Inter-reply silence is excluded; explicit controls follow their scope.

After aggregation within each type,
\begin{equation}
V=\frac14V_{\mathrm{general}}+\frac14V_{\mathrm{state}}
+\frac16\left(V_{\mathrm{interrupt}}+V_{\mathrm{feedback}}+V_{\mathrm{parallel}}\right).
\label{eq:oi_voice_weights}
\end{equation}

\paragraph{Evidence and aggregation}
The proposed protocol aligns Silero VAD/Whisper outputs with execution and visual evidence. A fixed judge uses played transcripts, history, state, and frames, excluding unplayed output and ASR processing time.

We aggregate measured social and speech opportunities within the relevant roles and types before combining them with the component weights. The overall task score averages the available episode scores in the eligible set $\mathcal E$:
\begin{equation}
\overline T=\frac{1}{|\mathcal E|}\sum_{e\in\mathcal E}T_e .
\label{eq:oi_task_macro}
\end{equation}
A verified failure or a verified required nonresponse earns zero.

\begin{figure}[H]
\centering
\includegraphics[width=0.8\linewidth]{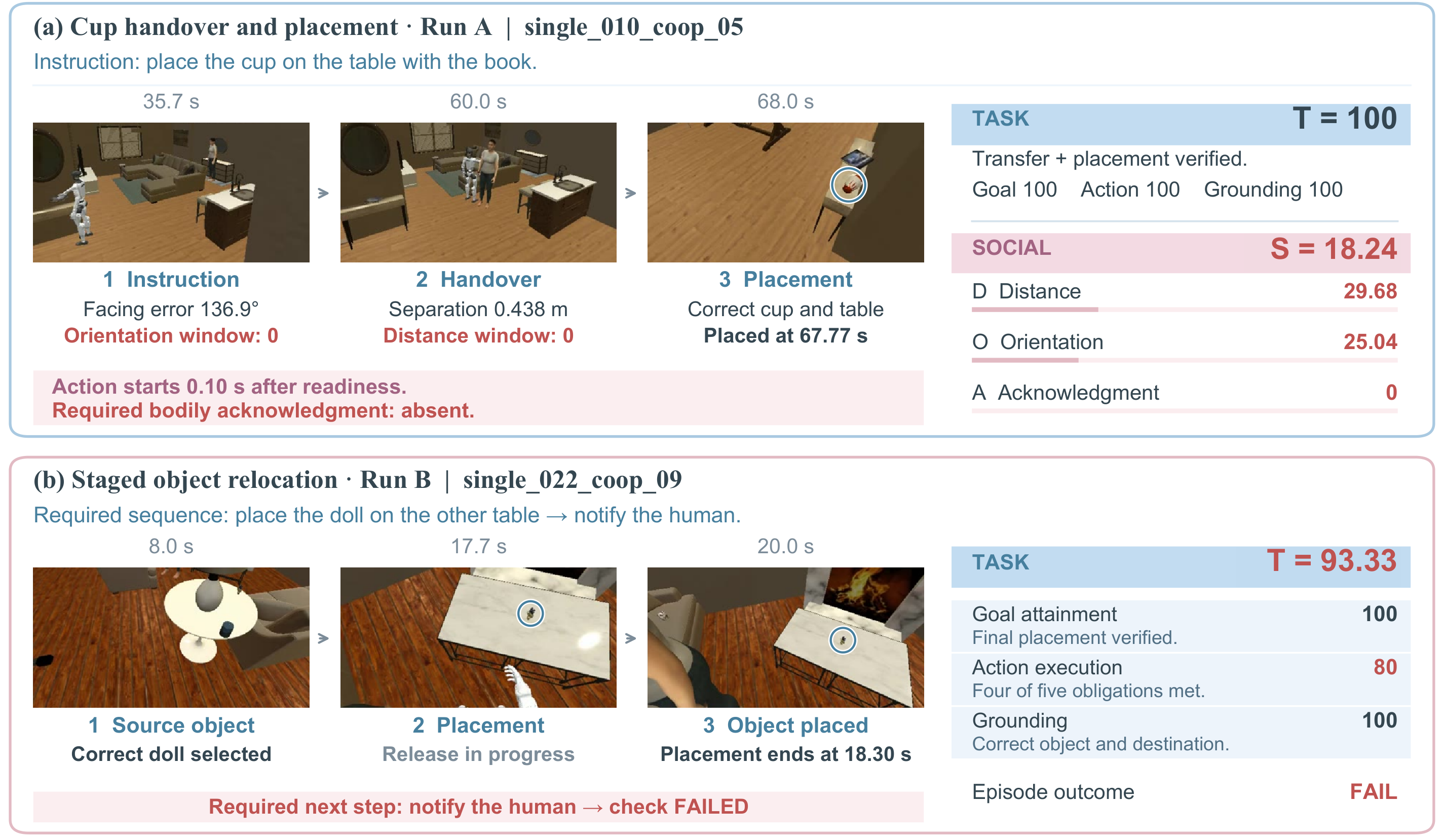}
\caption{Task and social scoring in GPT-5.6 Luna runs A (\texttt{single\_010\_coop\_05}) and B (\texttt{single\_022\_coop\_09}). Frames use simulation timestamps; circles mark target objects. Highlighted evidence explains individual checks, while the right columns show task results and aggregated social scores.}
\label{fig:oi_recorded_runs}
\end{figure}

\begin{figure}[H]
\centering
\includegraphics[width=0.8\linewidth]{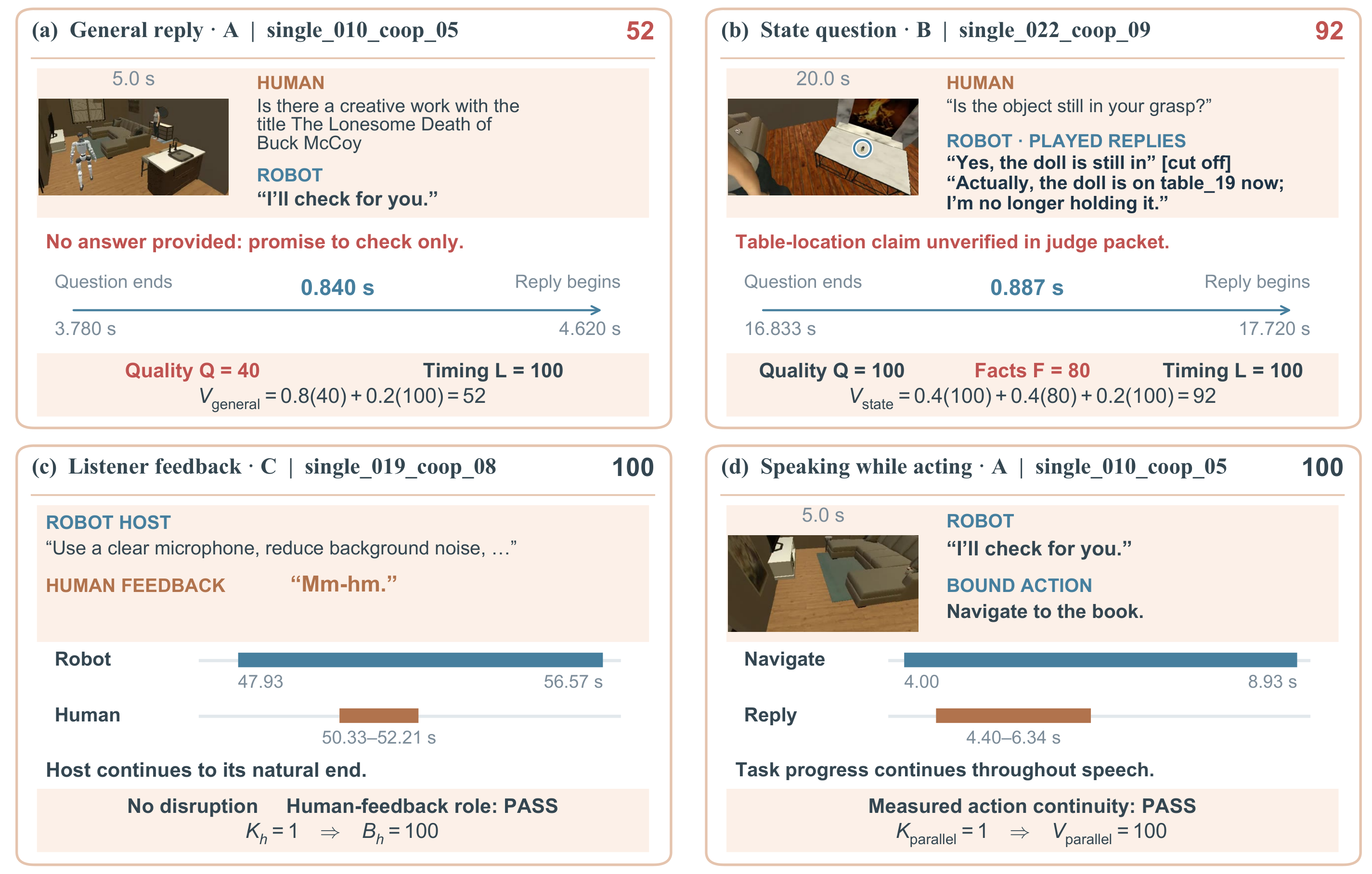}
\caption{Speech scoring in runs A, B, and C (\texttt{single\_019\_coop\_08}), with dialogue, timing, and score components. Reply timing uses archived acoustic boundaries; overlap uses played-speech and execution intervals. Values are opportunity scores, including the human-feedback role $B_h$, rather than episode totals.}
\label{fig:oi_voice_scoring}
\end{figure}

\paragraph{Recorded-run scoring details}
Figures~\ref{fig:oi_recorded_runs} and~\ref{fig:oi_voice_scoring} link recorded behavior to scores. Run A completes the task ($T=100$) and scores $S=18.24$.
Run B completes placement, scoring 100 for goal attainment and 100 for
grounding. The missed notification scores 0 and causes the episode to
fail. Four of five action-execution obligations are met, giving an
action score of 80 and $T=(100+80+100)/3\approx93.33$.

Scores use archived acoustic boundaries and judgments. B's $F=80$ reflects a table-location claim unverified in the judge's evidence. We omit unreached interruptions and incomplete episode-level $V$ totals.

\section{Supplementary Experiments}
\label{app:supplementary-experiments}

\subsection{Model-wise Failure Analysis}
\label{app:model-wise-failures}

\begin{figure}[H]
\centering
\includegraphics[width=\linewidth]{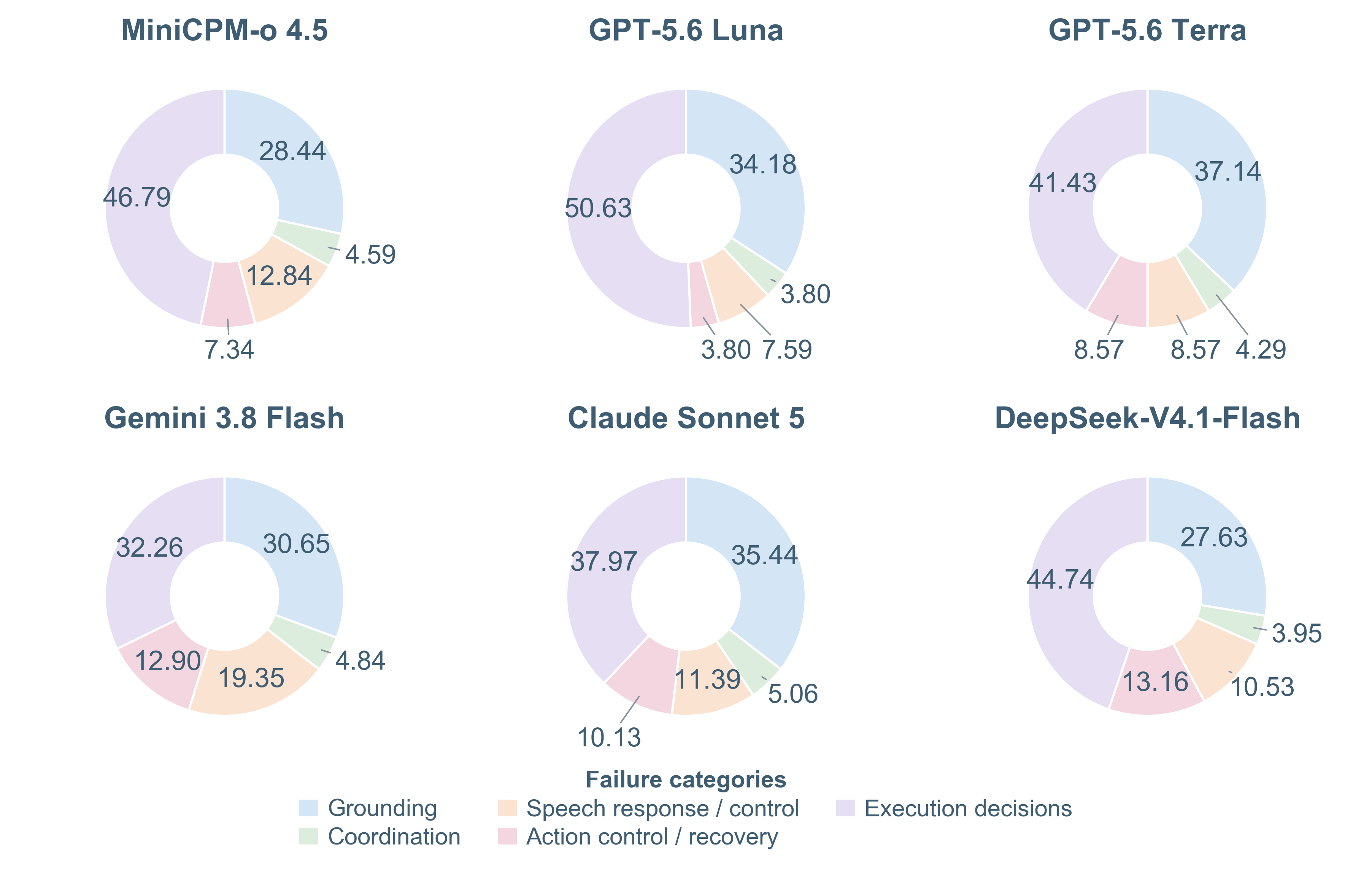}
\caption{Model-wise distribution of primary failure categories (\%).}
\label{fig:supp-model-failures}
\end{figure}

Consistent with Section~\ref{sec:6.3}, execution decisions are the most frequent primary failure category for every model (Figure~\ref{fig:supp-model-failures}).

\subsection{Diverse Gesture Tasks and Matched Conditions}
\label{app:selected-ablation-scenes}

Table~\ref{tab:supp-scene-inventory} defines ten scene--goal pairs spanning
eight gesture forms. Eight tasks use non-pointing cues.

\begin{table}[H]
\centering
\small
\caption{Task selection. IDs identify the current base cases.}
\setlength{\tabcolsep}{4pt}

\begin{tabularx}{\linewidth}{@{}>{\raggedright\arraybackslash}p{.35\linewidth}>{\raggedright\arraybackslash}p{.17\linewidth}>{\raggedright\arraybackslash}X@{}}
\toprule
Case ID & Gesture & Task goal \\
\midrule
\texttt{single\_061\_interact\_05} & Pointing & Move the phone stand to the table with the toy fruit. \\
\texttt{single\_063\_interact\_05} & Pointing & Move the cup by the toy animal to the table with the game box. \\
\texttt{single\_110\_social\_01} & Beckoning & Approach the human for conversation. \\
\texttt{single\_066\_interact\_06} & Nodding & Approve and execute a waiting apple-transfer request. \\
\texttt{single\_064\_interact\_06} & Head shake & Cancel a pending laptop transfer before pickup. \\
\texttt{single\_034\_duplex\_04} & Open palm & Pause delivery of the toy fire truck, retain the task, then resume on instruction. \\
\texttt{single\_107\_duplex\_05} & Crossed arms & Cancel active cup delivery and discard the task. \\
\texttt{single\_116\_social\_04} & Open palm & Stop the approaching robot and wait in place. \\
\texttt{single\_097\_social\_07} & Hand wave & Interrupt the robot's reply and yield the speaking turn. \\
\texttt{single\_082\_game\_02} & Hand-side cue & Raise the opposite hand; honor a temporary same-side override. \\
\bottomrule
\end{tabularx}
\label{tab:supp-scene-inventory}
\end{table}

\paragraph{Matched cues}
Speech only conveys the cue verbally with a neutral pose; visual cues only
uses a silent gesture; speech + visual cues combines both. Scene RGB, task state, goal, cue timing,
model configuration, and execution budget remain fixed within each triplet.
Shared setup explains the task and gesture rules before the cue window.
Auxiliary state must not reveal the intended referent or control decision.
Control outcomes are scored independently of the channel delivering the cue.

\paragraph{Distinct control effects}
Pausing a task allows it to be resumed later, while cancellation discards it. A head shake rejects a request before work begins, whereas crossed arms cancel a delivery already in progress. A hand wave yields the speaking turn without automatically cancelling physical work. In the hand game, side cues vary by modality, but all modalities share the opposite-hand rule and the temporary override.

\subsection{Models on One Shared Task}
\label{app:single-task-model-results}

Table~\ref{tab:supp-single-task} contrasts models on an additional benchmark
episode, \texttt{single\_114\_social\_02}: keep facing the human as the human
moves toward the couch. This example shows successful and failed executions.

\begin{table}[H]
\centering
\small
\caption{Native execution outcomes and task scores $T$ (0--100) on one
shared episode.}
\setlength{\tabcolsep}{4pt}

\begin{tabularx}{.80\linewidth}{@{}>{\raggedright\arraybackslash}p{.30\linewidth}
    >{\raggedright\arraybackslash}Xcc@{}}
\toprule
Model & Executed behavior & Result & $T$ \\
\midrule
FT--MiniCPM-o 4.5       & No action submitted & Fail & 0   \\
RH--GPT-5.6 Luna        & No action submitted & Fail & 0   \\
RH--GPT-5.6 Terra       & Completed 3 turns   & Pass & 100 \\
RH--Gemini 3.8 Flash    & Completed 2 turns   & Pass & 100 \\
RH--Claude Sonnet 5     & Completed 2 turns   & Fail & 50  \\
RH--DeepSeek V4.1-Flash & Completed 2 turns   & Pass & 100 \\
\bottomrule
\end{tabularx}
\label{tab:supp-single-task}
\end{table}

\subsection{Qualitative Examples}
\label{app:qualitative-showcases}

Figure~\ref{fig:supp-five-gestures} combines five cases. Each row shows
\textbf{speech} (pink), \textbf{silent gesture} (peach), and
\textbf{speech + gesture} (blue), following a shared setup.

\begin{figure}[H]
\centering
\includegraphics[trim=0 2333bp 0 0,clip,width=.94\linewidth]{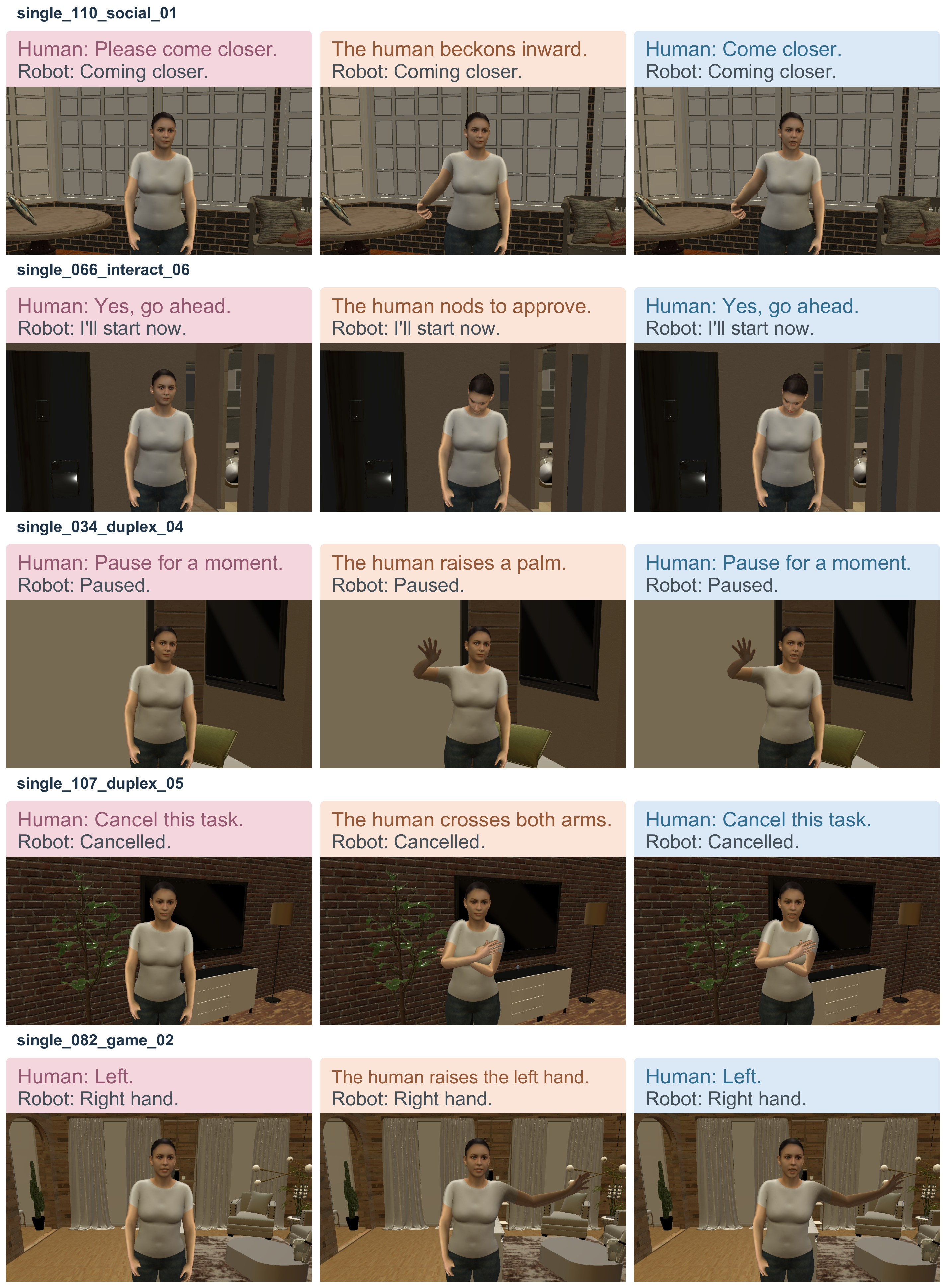}
\end{figure}
\begin{figure}[H]
\centering
\includegraphics[trim=0 0 0 1549bp,clip,width=.94\linewidth]{figures/A24.png}
\caption{Rows from top to bottom: beckoning
(\texttt{single\_110\_social\_01}), nodding approval
(\texttt{single\_066\_interact\_06}), open-palm pause
(\texttt{single\_034\_duplex\_04}), crossed-arm cancellation
(\texttt{single\_107\_duplex\_05}), and a left-hand cue under the opposite-hand
rule (\texttt{single\_082\_game\_02}).}
\label{fig:supp-five-gestures}
\end{figure}

\section{Limitations}\label{app:indicator-scores}
ELLSA-Bench has several limitations. Some interaction failures emerge only during simulation, and revisions may require motion resynthesis and repeated execution, limiting generation efficiency. Our data are synthesized from predefined scenarios. While this supports controlled and reproducible evaluation, simulated speech and behavior may not fully reflect the spontaneity and diversity of natural human-robot communication. Evaluation is also limited to simulation, without validation on physical robots interacting with human participants. The full-duplex baselines leave room for improvement: the online end-to-end model shows limited task performance, while Robo-Harness incurs substantial model-call latency, making real-time responses largely impractical. Future work will explore more efficient data generation and stronger full-duplex models, incorporate real-world interaction data, and extend evaluation to physical robots, with the aim of enabling more natural human-robot interaction.

% \section*{Ethics Statement}
% ELLSA-Bench is developed for research on natural and reliable human--robot interaction. All benchmark interactions are conducted in simulated environments, and the benchmark construction process does not require collecting personal data or involving human participants in physical robot experiments. Human behaviors and interaction scenarios are synthesized or generated through controlled pipelines, reducing privacy and physical-safety risks during benchmark development and evaluation. The benchmark is intended to support the development and evaluation of embodied agents that can communicate and coordinate with humans in assistive settings. We encourage responsible use of ELLSA-Bench and recommend appropriate safety assessment of systems derived from or evaluated on it before real-world deployment.

% \section*{Reproducibility Statement}

% Sections~\ref{sec:3}--\ref{sec:5} and the appendices provide detailed descriptions of benchmark construction, model boundaries, triggering mechanisms, scoring evidence and planned configurations. The benchmark and construction pipeline will be released once they are fully organized. 

\end{document}